\pdfoutput=1
\PassOptionsToPackage{table}{xcolor}
\def\EXTENDED{}
\documentclass[letterpaper]{article}
\usepackage{aaai2027}

\usepackage[hyphens]{url}
\usepackage{graphicx}
\usepackage{natbib}
\usepackage{caption}
\usepackage{microtype}

\usepackage{amsmath,amssymb}

\usepackage{booktabs}
\usepackage{array}
\usepackage{multirow}

\usepackage{xcolor}

\usepackage{enumitem}
\usepackage{algpseudocode}
\usepackage{algorithm}

\usepackage[capitalize]{cleveref}

\newif\ifextended
\ifdefined\EXTENDED \extendedtrue \fi
\newcommand{\appxext}[1]{Appendix~#1\ifextended\else{} of the extended version\fi}
\newcommand{\appx}[1]{Appendix~#1}
\newcommand{\appxs}[1]{Appendices~#1}

\title{LiRA-Merge: Online Model Merging for Test-Time Modality Rebalancing in LiDAR--RADAR 3D Detection}

\author{
    Wooseong Jeong\equalcontrib,
    Yujeong Chae\equalcontrib,
    Kuk-Jin Yoon\corresponding
}
\affiliations{
    Korea Advanced Institute of Science and Technology (KAIST)\\
    stk14570@kaist.ac.kr, yujeong@kaist.ac.kr, kjyoon@kaist.ac.kr
}

\begin{document}

\maketitle

\begin{abstract}
LiDAR--RADAR 3D detectors typically learn a fixed fusion strategy, yet deployment conditions can substantially alter sensor reliability. Adverse weather changes the relative usefulness of LiDAR and RADAR while both remain available, whereas sensor failure can remove one modality entirely. Existing online test-time adaptation (TTA) and model-merging methods can mitigate distribution shifts but often remain vulnerable to adverse weather and complete modality loss. We introduce LiRA-Merge, which performs online TTA by merging source-derived task vectors that encode different modality-reliance patterns. Rather than freely updating detector parameters, LiRA-Merge restricts adaptation to the directions spanned by these modality-reliance task vectors in the cross-modal interaction and detection-head layers and optimizes only their merging weights using entropy minimization. LiRA-Merge further routes batch-normalization statistics and coefficient initialization according to the available sensors. This structured update rebalances LiDAR--RADAR reliance online while reducing the instability and computational cost of unconstrained parameter-space adaptation. We evaluate clear-to-adverse weather shifts on K-RADAR and complete LiDAR or RADAR loss across K-RADAR, View of Delft, and nuScenes. Across these settings, LiRA-Merge achieves strong performance under adverse conditions while maintaining robustness to missing modalities. It also operates efficiently in an online setting, requiring substantially less time than competing methods.
\end{abstract}

\begin{links}
    \link{Code}{https://github.com/wooseong97/LiRA-Merge}
\end{links}
\section{Introduction}
\label{sec:intro}

Reliable 3D object detection under changing environmental and sensor conditions is essential for safe autonomous driving. LiDAR and RADAR are often combined because they provide complementary sensing capabilities: LiDAR captures precise geometric structure, whereas RADAR offers long-range measurements and greater resilience to adverse weather~\citep{zhang2023perception,survey}. However, the relative usefulness of the two modalities is not fixed at deployment. Adverse weather can change how much the detector should rely on each sensor while both remain available, and sensor failure can make either LiDAR or RADAR entirely unavailable. A robust LiDAR--RADAR detector must therefore adjust its modality reliance as the sensing condition changes.

Despite this need, LiDAR--RADAR detectors are typically optimized for a fixed source-domain sensor distribution and therefore encode a largely static fusion behavior. Our experiments show that strong fusion detectors degrade substantially under clear-to-adverse weather shifts and can nearly collapse when the modality on which they primarily rely becomes unavailable. Online test-time adaptation (TTA) mitigates such shifts by updating feature statistics, predictions, or detector parameters using unlabeled target streams~\citep{wang2020tent,wang2022continual,chen2024dpo,reg_tta3d}. Recent checkpoint-based methods instead maintain and recombine models adapted along the target trajectory~\citep{chen2025mos,yang2025codemerge}. Although these approaches can improve target-domain performance, they either adapt within a broad parameter space or require storing and processing additional target-adapted checkpoints, without directly exploiting source-trained directions that capture changes in LiDAR--RADAR reliance. This can lead to unstable adaptation and substantial online computation under severe weather shifts and complete modality loss.

We propose LiRA-Merge, short for \textbf{Li}DAR--\textbf{RA}DAR Adaptive Merging, an online model-merging framework for test-time modality rebalancing. LiRA-Merge represents different LiDAR--RADAR reliance patterns using source-derived task vectors and uses them as structured directions for adaptation. Rather than freely updating the detector or maintaining a bank of target-adapted checkpoints, it optimizes only the weights that combine these vectors using unlabeled target data. By restricting adaptation to source-trained modality-rebalancing directions, LiRA-Merge adjusts the relative use of LiDAR and RADAR under both adverse weather and complete modality loss.

LiRA-Merge consists of two stages. In Stage 1, source-derived task vectors encoding different LiDAR--RADAR reliance patterns are constructed and applied to the cross-modal interaction and detection-head layers, where they define structured directions for modality fusion and directly influence the resulting predictions. In Stage 2, at deployment, entropy minimization is performed to update only the corresponding merging weights, while the task-vector directions remain fixed. This compact update space limits parameter drift under severe sensor-level shifts and reduces online computation compared with methods that adapt broader detector parameters or maintain target-checkpoint banks. LiRA-Merge thereby provides stable modality rebalancing with efficient online adaptation.

We evaluate LiRA-Merge under clear-to-adverse weather shifts on K-RADAR~\citep{kradar} and complete LiDAR or RADAR loss across K-RADAR, View of Delft (VoD)~\citep{apalffy2022}, and nuScenes~\citep{caesar2020nuscenes}. LiRA-Merge improves robustness under adverse weather and missing-modality conditions relative to competing online adaptation methods in most settings. Its restricted update space also lowers online adaptation cost, running approximately $2\times$ faster than the fastest competing online method.

\noindent Our contributions are summarized as follows:
\begin{itemize}[leftmargin=1.5em]
    \item We formulate test-time modality rebalancing as online model merging over source-derived task vectors that encode different LiDAR--RADAR reliance patterns.
    \item We introduce LiRA-Merge, which restricts adaptation to these task-vector directions in the cross-modal interaction and detection-head layers, routes batch normalization (BN) statistics and coefficient initialization according to the available sensors, and optimizes only their merging weights using unlabeled target data, enabling stable and efficient online adaptation.
    \item We evaluate clear-to-adverse weather shifts and complete modality loss across K-RADAR, VoD, and nuScenes against offline merging controls and online TTA baselines, demonstrating improved robustness and approximately $2\times$ faster online adaptation than the fastest competing method.
\end{itemize}

\section{Related Work}
\label{sec:relwork}

\noindent\textbf{3D Object Detection with LiDAR and RADAR.}
LiDAR provides precise geometry, while RADAR offers long-range sensing and robustness to adverse weather. Earlier approaches incorporated RADAR into image or BEV representations~\citep{yang2020radarnet,nobis2021radar,wang2020high,wang2022multi,Wang_2023_CVPR}. Elevation-aware 4D RADAR~\citep{kradar,tan20223,kong2023rtnh+,liu2023smurf} further enabled direct LiDAR--RADAR fusion through feature interaction, alignment, denoising, and gated aggregation~\citep{craft,cramnet,interfusion,chae2024towards,chae2024lidar,l4dr}. However, these detectors generally preserve fusion behavior learned under the source-domain sensor distribution. Further fusion architectures are discussed in \appxext{D}.

\vspace{2pt}
\noindent\textbf{Cross-Domain 3D Perception.}
3D detectors are vulnerable to domain shifts, point-density changes, sensor corruption, and missing inputs~\citep{eskandar2024empirical}. Domain generalization anticipates such shifts during source training~\citep{robo3d,paek2025asf}, whereas domain adaptation aligns representations using target data~\citep{uda,Chang2024CMDACA,chen2024cmt}. Test-time adaptation updates statistics, predictions, or parameters from unlabeled target streams using entropy, consistency, reconstruction, or self-calibration~\citep{wang2020tent,wang2022continual,vs2023towards,chen2024dpo,reg_tta3d,mirza2023mate,lin2024monotta,hu2025adaptive,jeong2025synchronizing}. LiRA-Merge focuses specifically on sensor-reliability shifts and adapts the detector's modality reliance rather than treating the detector as a single model to be broadly updated for the target domain.

\vspace{2pt}
\noindent\textbf{Model Merging.}
Model merging combines checkpoints in parameter space as an efficient alternative to ensembles, multi-task training~\citep{jeong2024quantifying,jeong2025selective,jeong2025resolving}, or separate deployment~\citep{arpit2022ensemble,wortsman2022model,li2022ensemble,lee2025interaction}. Existing methods include task-vector addition~\citep{ilharco2023editing,yang2024model}, conflict-aware merging~\citep{yadav2023ties,yu2024language}, unsupervised coefficient optimization at the layer or parameter-block level~\citep{yang2023adamerging,zhang2024knowledge,le2026continual}, and label-free merging of LoRA adapters~\citep{jeong2026preference,lee2026labelfree}. While these methods typically produce a fixed model, recent TTA approaches merge checkpoints online: MOS~\citep{chen2025mos} assembles historical checkpoints from a trajectory bank, and CodeMerge~\citep{yang2025codemerge} retrieves target-adapted checkpoints using detector-feature fingerprints. Unlike methods that combine task capabilities into a static model or reuse checkpoints produced along a target adaptation trajectory, LiRA-Merge organizes source-side modality specialists into a fixed basis for online modality rebalancing, with BN statistics and coefficient initialization routed by sensor state.

\begin{figure*}[t!]
\begin{center}
\includegraphics[width=\linewidth]{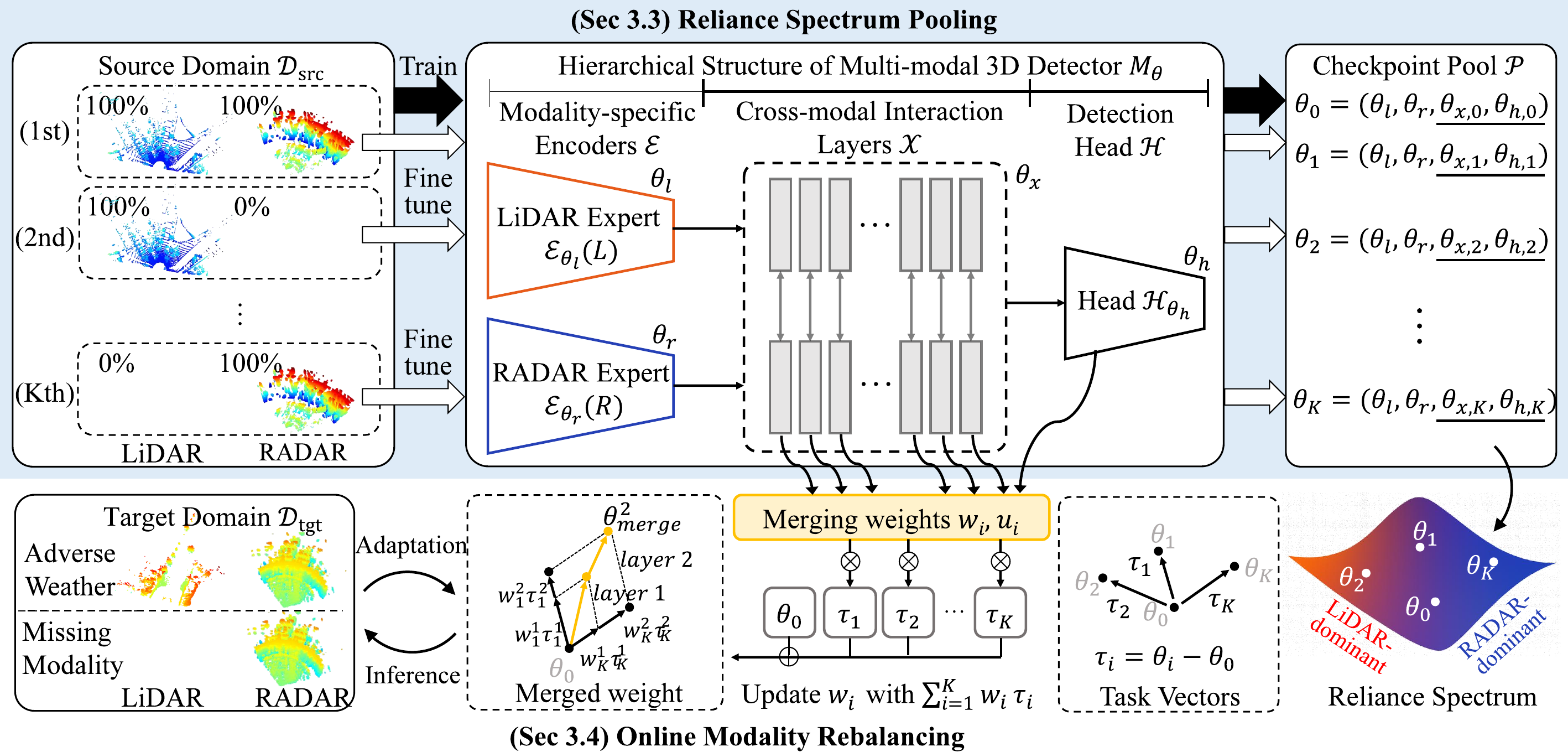}
\end{center}
\caption{\textbf{Overview of LiRA-Merge.} Stage~1 derives $K$ modality-reliance experts from a common source detector, implemented as $K{=}3$ experts (Full, LiDAR-only, and RADAR-only), and constructs task vectors that encode different modality-reliance patterns in the cross-modal interaction and detection-head layers. During online test-time adaptation, Stage~2 forms combinations of these fixed task vectors and updates only their merging weights using unlabeled target inputs. The modality encoders and source-derived task vectors remain frozen throughout deployment.}
\label{fig}
\label{fig:overall}
\end{figure*}

\section{Method}

\subsection{Problem Definition}
\label{sec:problem_definition}

We study label-free online test-time adaptation for LiDAR--RADAR 3D object detection under adverse-weather shifts and complete modality loss. Adverse weather changes the relative reliability of LiDAR and RADAR while both remain available, whereas complete modality loss removes either LiDAR or RADAR from the detector input. These changes may occur separately or jointly. Let
$\mathcal{A}=\{\mathrm{Full},-\mathrm{L},-\mathrm{R}\}$
denote the modality-availability states, where $-\mathrm{L}$ and $-\mathrm{R}$ indicate missing LiDAR and missing RADAR, respectively.

\vspace{2pt}
\noindent\textbf{Detector Architecture.}
A LiDAR--RADAR detector $\mathcal{M}_{\theta}$ consists of a LiDAR encoder $\mathcal{E}^{L}_{\theta_L}$, a RADAR encoder $\mathcal{E}^{R}_{\theta_R}$, cross-modal interaction layers $\mathcal{X}_{\theta_x}$, and detection heads $\mathcal{H}_{\theta_h}$:
\begin{equation}
\mathcal{M}_{\theta}(L,R)
=
\mathcal{H}_{\theta_h}
\left(
\mathcal{X}_{\theta_x}
\big(
\mathcal{E}^{L}_{\theta_L}(L),
\mathcal{E}^{R}_{\theta_R}(R)
\big)
\right),
\end{equation}
where $\theta=(\theta_L,\theta_R,\theta_x,\theta_h)$. For availability state $a\in\mathcal{A}$, let $(L^{a},R^{a})=\operatorname{Mask}_{a}(L,R)$ denote the corresponding full- or missing-modality input.

\vspace{2pt}
\noindent\textbf{Source and Target Streams.}
Let $D_{\mathrm{src}}=\{(L_i^{\mathrm{src}},R_i^{\mathrm{src}},G_i^{\mathrm{src}})\}_{i=1}^{n_{\mathrm{src}}}$ be a labeled source dataset used to train the source checkpoint $\theta_0$. At deployment, the detector receives a naturally ordered unlabeled target stream $\{(L_t^{a_t},R_t^{a_t})\}_{t=1}^{T}$, whose weather condition and modality availability may differ from the source. Here, $t$ is the frame index and $T$ is the total number of frames. No target labels or separate target-domain calibration set are available.

\vspace{2pt}
\noindent\textbf{Online TTA Protocol and Objective.}
At frame $t$, the detector first emits
\begin{equation}
\hat{y}_t
=
\mathcal{M}_{\theta_t}
(L_t^{a_t},R_t^{a_t}),
\end{equation}
and then updates its state using only unlabeled observations available up to frame $t$ to obtain $\theta_{t+1}$. The ideal objective is to minimize the cumulative target detection risk
\begin{equation}
\frac{1}{T}
\sum_{t=1}^{T}
\mathcal{L}_{\mathrm{det}}
\left(
\mathcal{M}_{\theta_t}(L_t^{a_t},R_t^{a_t}),
G_t
\right),
\end{equation}
where the target annotations $G_t$ are unavailable during adaptation and are used only for evaluation. LiRA-Merge realizes this online objective by restricting $\theta_t$ to combinations of source-derived modality-reliance task vectors.

\subsection{LiRA-Merge Overview}
\label{sec:lira_overview}

As illustrated in \cref{fig:overall}, LiRA-Merge performs online modality rebalancing in two stages. In Stage~1, it derives Full, LiDAR-only, and RADAR-only experts from a common source-trained detector. Their parameter differences from the reference detector define task vectors that encode distinct LiDAR--RADAR reliance patterns. We construct these task vectors only for the cross-modal interaction and detection-head layers, while keeping the modality encoders fixed.

In Stage~2, LiRA-Merge forms the deployed detector through combinations of the source-derived task vectors. For each unlabeled target input, entropy minimization updates only the corresponding merging weights, while the source experts and task-vector directions remain fixed. A lightweight modality-availability router selects the appropriate batch-normalization statistics and coefficient initialization when the available sensor configuration changes.

\subsection{Reliance Spectrum Pooling}
\label{subsec:rel_spec}

Reliance Spectrum Pooling constructs source-derived experts that encode different LiDAR--RADAR reliance patterns while preserving parameter alignment for subsequent merging.

\vspace{2pt}
\noindent\textbf{Source Expert Construction.}
We first train a reference checkpoint $\theta_0$ using LiDAR--RADAR retention augmentation. This reference provides a common initialization that is exposed to varying modality availability, rather than being specialized to a single sensor configuration. Starting from $\theta_0$, we fine-tune three experts under fixed source-side input configurations: Full input $\theta_{\mathrm F}$, LiDAR-only input $\theta_{\mathrm L}$, and RADAR-only input $\theta_{\mathrm R}$. During expert fine-tuning, the modality encoders remain frozen so that the resulting parameter differences primarily capture changes in cross-modal interaction and detection behavior. The resulting expert pool is
\begin{equation}
\mathcal{P}
=
\{\theta_i\}_{i=0}^{K}
=
\{\theta_0,\theta_{\mathrm F},\theta_{\mathrm L},\theta_{\mathrm R}\},
\qquad K=3,
\label{eq:expert_pool}
\end{equation}
where $K$ denotes the number of non-reference experts. Because all experts are derived from the same reference checkpoint, their parameter differences can be used as aligned task vectors for online merging.

\vspace{2pt}
\noindent\textbf{Condition-Specific Initialization and Routing.}
For each state $a\in\mathcal A$, we store a source-derived BN buffer $B^a$ and fixed merging-weight initialization $(w_0^a,u_0^a)$. BN buffers contain running means and variances estimated under the corresponding source-side Full, LiDAR-only, or RADAR-only input configuration; because they are persistent statistics rather than trainable parameters, they are excluded from task-vector interpolation. Ordering the non-reference task vectors as $[\mathrm{Full},\mathrm{LiDAR\mbox{-}only},\mathrm{RADAR\mbox{-}only}]$, the interaction and head coefficients are initialized to $(1/3,1/3,1/3)$ for Full, $(0,0,0.8)$ for $-\mathrm L$, and $(0,0.8,0)$ for $-\mathrm R$.

Let $W_t$ denote the four-frame raw-sensor window ending at frame $t$, and let $\phi(W_t)$ be its source-normalized sensor-statistic representation. A source-trained router $g_\psi$ predicts the route
\begin{equation}
\hat a_t
=
\arg\max_{a\in\mathcal A}
[g_\psi(\phi(W_t))]_a.
\label{eq:route_prediction}
\end{equation}
The router is trained only on source windows with the corresponding modality masks and does not access target labels, detector predictions, or target-performance feedback. At deployment, $\hat a_t$ selects only $B^{\hat a_t}$ and $(w_0^{\hat a_t},u_0^{\hat a_t})$; all source-derived task vectors remain available for subsequent online rebalancing. Router architecture and feature details are provided in \appx{B}.

The complete source construction and online adaptation procedure is summarized in \cref{alg:lira-merge}.

\begin{algorithm}[t]
\caption{LiRA-Merge}
\label{alg:lira-merge}
\begin{algorithmic}[1]
\Require source dataset $D_{\mathrm{src}}$, reference checkpoint $\theta_0$, unlabeled target stream $\{(L_t^{a_t},R_t^{a_t})\}_{t=1}^{T}$, step size $\eta$
\Ensure online predictions $\{\hat y_t\}_{t=1}^{T}$

\Statex \textbf{Stage 1: Reliance Spectrum Pooling}
\State Derive $\theta_{\mathrm F}$, $\theta_{\mathrm L}$, and $\theta_{\mathrm R}$ from $\theta_0$ using Full, LiDAR-only, and RADAR-only source inputs
\State Construct task vectors $\tau_i=\theta_i-\theta_0$ for the interaction and detection-head layers
\State Estimate route-specific BN buffers $\{B^a\}_{a\in\mathcal A}$ from route-masked source data
\State Set fixed coefficient initializations $\{(w_0^a,u_0^a)\}_{a\in\mathcal A}$
\State Train $g_\psi:\phi(W)\rightarrow\mathcal A$ using route-masked source windows
\State Freeze $\theta_0$, $\{\tau_i\}$, $\{B^a\}$, and $\psi$

\Statex \textbf{Stage 2: Online Modality Rebalancing}
\State $\hat a_{\mathrm{prev}}\gets\varnothing$
\For{$t=1,\ldots,T$}
    \State Construct the four-frame window $W_t$
    \State $\hat a_t\gets\arg\max_{a\in\mathcal A}[g_\psi(\phi(W_t))]_a$
    \If{$\hat a_t\neq\hat a_{\mathrm{prev}}$}
        \State $(w_t,u_t)\gets(w_0^{\hat a_t},u_0^{\hat a_t})$
    \EndIf
    \State $B_t\gets B^{\hat a_t}$
    \State $\hat y_t\gets
    \mathcal{M}_{\theta(w_t,u_t),B_t}
    (L_t^{a_t},R_t^{a_t})$
    \Comment{predict before update}
    \State Construct foreground candidates $\Omega_t$ and compute the frame-level loss $\mathcal{L}_{\mathrm{ent}}(\hat y_t)$ averaged over $\Omega_t$
    \State $w_{t+1}\gets w_t-\eta\nabla_{w_t}\mathcal{L}_{\mathrm{ent}}(\hat y_t)$
    \State $u_{t+1}\gets u_t-\eta\nabla_{u_t}\mathcal{L}_{\mathrm{ent}}(\hat y_t)$
    \State $\hat a_{\mathrm{prev}}\gets\hat a_t$
\EndFor
\end{algorithmic}
\end{algorithm}

\subsection{Online Modality Rebalancing}
\label{subsec:multi_rebal}

LiRA-Merge represents each source-derived expert as a task vector relative to the common reference checkpoint~\citep{ilharco2023editing,yadav2023ties,yang2023adamerging}. For non-reference expert $i\in\{1,\ldots,K\}$, layer $\ell$, and module $b\in\{x,h\}$, we define $\tau_{i,b}^{\ell}=\theta_{i,b}^{\ell}-\theta_{0,b}^{\ell}$. LiRA-Merge applies these task vectors only to the cross-modal interaction and detection-head layers:
\begin{equation}
\begin{aligned}
\theta_{x}^{\ell}(w)
&=
\theta_{0,x}^{\ell}
+
\sum_{i=1}^{K}
w_i\tau_{i,x}^{\ell},
\\
\theta_{h}^{\ell}(u)
&=
\theta_{0,h}^{\ell}
+
\sum_{i=1}^{K}
u_i\tau_{i,h}^{\ell}.
\end{aligned}
\label{eq:merging_combined}
\end{equation}
Here, $w_i$ and $u_i$ are merging weights for the interaction and detection-head modules, respectively. The modality encoders, reference checkpoint, source experts, and task vectors remain fixed throughout deployment.

\vspace{2pt}
\noindent\textbf{Coefficient-Space Online Adaptation.}
At frame $t$, the current merging weights $(w_t,u_t)$, together with the router-selected BN buffer $B_t=B^{\hat a_t}$, define the deployed detector. Following the prediction-before-update protocol, LiRA-Merge first produces
\begin{equation}
\hat y_t
=
\mathcal{M}_{\theta(w_t,u_t),B_t}
\big(L_t^{a_t},R_t^{a_t}\big).
\label{eq:online_prediction}
\end{equation}
It then adapts only $(w_t,u_t)$ using the current unlabeled target input. This restricts online adaptation to combinations of the source-trained modality-rebalancing directions rather than updating the detector parameters directly.

\vspace{2pt}
\noindent\textbf{Entropy-Based Merging-Weight Update.}
Dense 3D detectors produce classification probabilities at many candidate locations, most of which correspond to background. To prevent high-confidence background predictions from dominating adaptation, we construct a label-free set $\Omega_t$ of foreground candidates. For a softmax detection head with class probabilities $p_{t,j,c}$, we minimize the classification entropy
\begin{equation}
\mathcal L_{\mathrm{ent}}(\hat y_t)
=
-\frac{1}{|\Omega_t|}
\sum_{j\in\Omega_t}
\sum_{c=1}^{C}
p_{t,j,c}\log p_{t,j,c}.
\label{eq:detection_entropy}
\end{equation}
For sigmoid-based heads, we use the corresponding Bernoulli entropy. Candidate selection and head-specific details are provided in \appx{B}. After emitting $\hat y_t$, this frame-level loss updates a single set of merging weights shared by all candidates, once per frame:
\begin{equation}
\begin{aligned}
w_{t+1}
&=
w_t-\eta\nabla_{w_t}
\mathcal L_{\mathrm{ent}}(\hat y_t),
\\
u_{t+1}
&=
u_t-\eta\nabla_{u_t}
\mathcal L_{\mathrm{ent}}(\hat y_t).
\end{aligned}
\label{eq:entropy_update}
\end{equation}
Only the merging weights are updated. When the predicted route changes, the corresponding source-defined BN buffer and fixed coefficient initialization are applied before the next prediction; no target-adapted checkpoint bank is maintained.

\begin{table*}[t]
\begin{center}
\renewcommand{\arraystretch}{1.05}
{\small
\setlength{\tabcolsep}{5.3pt}
\begin{tabular}{l *{7}{r@{\,/\,}l}}
\toprule
\multirow{2}{*}{Method} & \multicolumn{14}{c}{Clear $\rightarrow$ Adverse} \\ \cmidrule(lr){2-15}
 & \multicolumn{2}{c}{Overcast} & \multicolumn{2}{c}{Fog} & \multicolumn{2}{c}{Rain} & \multicolumn{2}{c}{Sleet} & \multicolumn{2}{c}{Light Snow} & \multicolumn{2}{c}{Heavy Snow} & \multicolumn{2}{c}{Avg.} \\ \midrule
BEVFusion & 88.30 & 76.40 & 64.20 & 54.90 & 74.00 & 62.10 & 23.50 & 18.80 & 71.90 & 59.40 & 55.60 & 42.80 & 62.90 & 52.40 \\ \midrule
\multicolumn{15}{c}{\textit{Offline Model-Merging Controls}} \\ \midrule
Weight Averaging & \textbf{67.50} & 38.50 & \textbf{69.10} & 28.30 & 64.20 & 30.80 & 50.80 & 13.80 & 63.70 & 29.10 & 62.60 & 26.30 & \textbf{63.00} & 27.80 \\
Task Arithmetic & 67.00 & 34.80 & 68.80 & 28.40 & \textbf{64.30} & 31.10 & 47.20 & \textbf{20.30} & 63.50 & 30.00 & 61.80 & 22.50 & 62.10 & 27.80 \\
TIES & 66.90 & \textbf{52.40} & 67.60 & \textbf{34.80} & 63.50 & \textbf{32.20} & 47.10 & 20.20 & \textbf{65.40} & \textbf{47.70} & \textbf{62.90} & \textbf{29.30} & 62.20 & \textbf{36.10} \\
AdaMerging & 60.30 & 32.20 & 67.70 & 26.60 & 62.90 & 29.20 & \textbf{51.30} & 12.40 & 63.60 & 27.80 & 62.50 & 24.30 & 61.40 & 25.40 \\
DARE-TIES & 65.50 & 34.50 & 69.00 & 28.10 & 64.10 & 31.10 & 47.00 & 20.20 & 64.00 & 30.10 & 62.00 & 22.30 & 61.90 & 27.70 \\ \midrule
\multicolumn{15}{c}{\textit{Test-Time Adaptation (TTA) Baselines}} \\ \midrule
Tent & \textbf{84.47} & \textbf{76.45} & 71.62 & 45.19 & 58.00 & 45.85 & 46.58 & \textbf{30.71} & 61.14 & 58.53 & 54.48 & 45.11 & 62.72 & 50.31 \\
CoTTA & 64.99 & 29.10 & 23.11 & 2.07 & 26.92 & 5.23 & 14.26 & 1.23 & 52.99 & 16.85 & 19.52 & 1.77 & 33.63 & 9.38 \\
MemCLR & 29.65 & 11.80 & 2.72 & 0.11 & 7.93 & 3.15 & 7.45 & 0.22 & 4.88 & 1.04 & 3.06 & 0.56 & 9.28 & 2.81 \\
DPO & 38.43 & 21.67 & 4.04 & 1.51 & 1.35 & 0.41 & 28.44 & 2.82 & 28.62 & 18.53 & 18.26 & 1.54 & 19.86 & 7.75 \\
Reg-TTA3D & 68.16 & 46.77 & 32.27 & 10.15 & 12.89 & 2.71 & 41.15 & 6.82 & 65.24 & 41.19 & 37.98 & 15.13 & 42.95 & 20.46 \\
CodeMerge & 70.40 & 48.77 & 71.31 & 39.98 & 64.76 & 37.39 & \textbf{47.33} & 16.58 & 67.03 & 39.52 & 61.27 & 34.80 & 63.68 & 36.17 \\
MOS & 66.64 & 57.28 & 44.13 & 21.19 & 43.62 & 27.12 & 32.29 & 17.14 & 24.27 & 17.16 & 9.51 & 9.09 & 36.74 & 24.83 \\
\rowcolor{blue!5}
LiRA-Merge & 83.76 & 71.79 & \textbf{82.21} & \textbf{59.26} & \textbf{78.54} & \textbf{60.39} & 34.45 & 24.33 & \textbf{79.37} & \textbf{69.66} & \textbf{62.81} & \textbf{50.08} & \textbf{70.19} & \textbf{55.92} \\ \bottomrule
\end{tabular}}
\caption{BEVFusion $AP_{BEV}/AP_{3D}$ under clear-to-adverse weather shifts. Rows are grouped by protocol. Offline model-merging controls produce one fixed checkpoint before test evaluation, whereas TTA methods, including LiRA-Merge, update on the naturally ordered unlabeled target stream. Bold marks the best within each block, and blue identifies LiRA-Merge.}
\label{tab:merge_comp_adv}
\end{center}
\end{table*}

\section{Experiments}
\label{sec:experiments}

\subsection{Experimental Setup}

\noindent\textbf{Datasets and Metrics.}
Our framework is evaluated on three multi-modal 3D object detection benchmarks: K-RADAR~\citep{kradar}, View of Delft (VoD)~\citep{apalffy2022}, and nuScenes~\citep{caesar2020nuscenes}. The main text reports K-RADAR weather shifts and summarizes cross-dataset missing-modality robustness, using standard $AP_{3D}$ and $AP_{BEV}$ metrics. Detailed dataset descriptions and evaluation criteria are provided in \appx{A}, while comprehensive VoD and nuScenes results are presented in \appx{E}.

\begin{table*}[t!]
\begin{center}
\captionsetup{width=0.92\textwidth}
{\small
\setlength{\tabcolsep}{2.8pt}
\begin{tabular}{l c *{12}{c} >{\columncolor{black!10}}c >{\columncolor{black!10}}c}
\toprule
\multirow{3}{*}{Methods} & \multirow{3}{*}{Metric} & \multicolumn{14}{c}{Clear $\rightarrow$ Adverse} \\ \cmidrule(lr){3-16}
 & & \multicolumn{2}{c}{Overcast} & \multicolumn{2}{c}{Fog} & \multicolumn{2}{c}{Rain} & \multicolumn{2}{c}{Sleet} & \multicolumn{2}{c}{Light Snow} & \multicolumn{2}{c}{Heavy Snow} & \multicolumn{2}{c}{Avg.} \\ \cmidrule(lr){3-4} \cmidrule(lr){5-6} \cmidrule(lr){7-8} \cmidrule(lr){9-10} \cmidrule(lr){11-12} \cmidrule(lr){13-14} \cmidrule(lr){15-16}
 & & (-R) & (-L) & (-R) & (-L) & (-R) & (-L) & (-R) & (-L) & (-R) & (-L) & (-R) & (-L) & (-R) & (-L) \\ \midrule
 & $AP_{BEV}$ & 88.60 & 0.00 & 63.40 & 2.50 & 74.30 & 0.70 & 24.40 & 0.00 & 77.40 & 2.20 & 56.00 & 4.60 & 64.02 & 1.67 \\
\multirow{-2}{*}{BEVFusion}
 & $AP_{3D}$ & 76.00 & 0.00 & 55.70 & 0.60 & 62.20 & 0.00 & 19.50 & 0.00 & 66.10 & 1.50 & 43.00 & 0.00 & 53.75 & 0.35 \\ \midrule
\multicolumn{16}{c}{\textit{Offline Model-Merging Controls}} \\ \midrule
 & $AP_{BEV}$ & 88.00 & 61.60 & 72.70 & 62.70 & 73.60 & 48.20 & 23.70 & 39.10 & 78.40 & 44.10 & 54.00 & 49.70 & \textbf{65.07} & \textbf{50.90} \\
\multirow{-2}{*}{Weight Averaging}
 & $AP_{3D}$ & 77.50 & 51.80 & 56.60 & 29.10 & 61.70 & 30.30 & 19.70 & 16.70 & 65.10 & 33.90 & 45.90 & 26.00 & \textbf{54.42} & \textbf{31.30} \\ \addlinespace[0.7pt]
 & $AP_{BEV}$ & 87.90 & 61.50 & 72.70 & 62.60 & 73.80 & 48.30 & 23.10 & 37.20 & 78.50 & 44.10 & 54.30 & 49.50 & 65.05 & 50.53 \\
\multirow{-2}{*}{Task Arithmetic}
 & $AP_{3D}$ & 76.60 & 52.20 & 56.20 & 29.40 & 61.70 & 31.00 & 16.60 & 9.40 & 65.50 & 34.10 & 46.00 & 26.40 & 53.77 & 30.42 \\ \addlinespace[0.7pt]
 & $AP_{BEV}$ & 87.80 & 61.50 & 72.70 & 62.40 & 73.60 & 48.30 & 23.50 & 37.20 & 78.30 & 44.10 & 54.50 & 49.50 & \textbf{65.07} & 50.50 \\
\multirow{-2}{*}{TIES}
 & $AP_{3D}$ & 77.40 & 52.20 & 56.40 & 28.40 & 61.60 & 31.00 & 19.40 & 9.40 & 65.40 & 34.10 & 45.90 & 26.40 & 54.35 & 30.25 \\ \addlinespace[0.7pt]
 & $AP_{BEV}$ & 87.90 & 60.50 & 72.80 & 60.30 & 73.60 & 47.70 & 23.60 & 39.20 & 78.50 & 43.70 & 53.90 & 49.70 & 65.05 & 50.18 \\
\multirow{-2}{*}{AdaMerging}
 & $AP_{3D}$ & 77.60 & 49.40 & 56.40 & 27.10 & 61.50 & 25.10 & 19.10 & 16.80 & 65.20 & 32.40 & 46.10 & 25.00 & 54.32 & 29.30 \\ \addlinespace[0.7pt]
 & $AP_{BEV}$ & 87.80 & 61.50 & 72.70 & 62.40 & 73.60 & 48.30 & 23.50 & 37.20 & 78.30 & 44.10 & 54.50 & 49.50 & \textbf{65.07} & 50.50 \\
\multirow{-2}{*}{DARE-TIES}
 & $AP_{3D}$ & 77.40 & 52.20 & 56.40 & 28.40 & 61.60 & 31.00 & 19.40 & 9.40 & 65.40 & 34.10 & 45.90 & 26.40 & 54.35 & 30.25 \\ \midrule
\multicolumn{16}{c}{\textit{Test-Time Adaptation (TTA) Baselines}} \\ \midrule
 & $AP_{BEV}$ & 86.30 & 66.83 & 66.19 & 47.89 & 50.45 & 28.71 & 12.69 & 36.33 & 69.39 & 26.35 & 47.69 & 35.44 & 55.45 & 40.26 \\
\multirow{-2}{*}{Tent}
 & $AP_{3D}$ & 76.04 & 58.51 & 45.39 & 24.55 & 40.82 & 19.44 & 9.17 & 23.31 & 66.11 & 25.85 & 45.28 & 27.25 & 47.14 & 29.82 \\ \addlinespace[0.7pt]
 & $AP_{BEV}$ & 88.01 & 62.87 & 68.88 & 26.66 & 60.47 & 22.56 & 24.58 & 12.28 & 77.35 & 35.01 & 49.99 & 19.32 & 61.55 & 29.78 \\
\multirow{-2}{*}{CoTTA}
 & $AP_{3D}$ & 78.57 & 50.19 & 42.15 & 3.24 & 40.44 & 5.98 & 17.25 & 1.83 & 57.20 & 15.00 & 32.82 & 2.26 & 44.74 & 13.08 \\ \addlinespace[0.7pt]
 & $AP_{BEV}$ & 65.56 & 49.51 & 2.48 & 15.56 & 4.59 & 18.74 & 2.84 & 11.33 & 17.05 & 18.87 & 3.27 & 17.26 & 15.97 & 21.88 \\
\multirow{-2}{*}{MemCLR}
 & $AP_{3D}$ & 45.26 & 7.06 & 1.22 & 0.27 & 1.77 & 3.29 & 0.61 & 2.03 & 11.38 & 13.34 & 1.79 & 4.43 & 10.34 & 5.07 \\ \addlinespace[0.7pt]
 & $AP_{BEV}$ & 84.37 & 66.28 & 29.16 & 59.22 & 19.73 & 47.71 & 8.76 & 31.66 & 66.32 & 39.09 & 30.83 & 49.17 & 39.86 & 48.86 \\
\multirow{-2}{*}{DPO}
 & $AP_{3D}$ & 69.89 & 59.62 & 8.66 & 26.28 & 5.65 & 27.81 & 0.93 & 14.82 & 25.11 & 27.10 & 1.64 & 25.13 & 18.65 & 30.13 \\ \addlinespace[0.7pt]
 & $AP_{BEV}$ & 88.37 & 61.93 & 73.59 & 30.74 & 73.48 & 40.23 & 22.12 & 29.79 & 77.92 & 45.66 & 54.64 & 42.04 & \textbf{65.02} & 41.73 \\
\multirow{-2}{*}{Reg-TTA3D}
 & $AP_{3D}$ & 77.86 & 53.70 & 57.20 & 11.68 & 53.15 & 10.55 & 14.55 & 8.69 & 66.94 & 40.14 & 46.38 & 23.27 & 52.68 & 24.67 \\ \addlinespace[0.7pt]
 & $AP_{BEV}$ & 88.35 & 61.67 & 73.32 & 63.46 & 74.25 & 47.90 & 20.88 & 38.18 & 77.96 & 45.88 & 54.01 & 50.25 & 64.80 & 51.22 \\
\multirow{-2}{*}{CodeMerge}
 & $AP_{3D}$ & 77.73 & 53.66 & 58.00 & 33.66 & 61.53 & 32.45 & 17.06 & 18.31 & 63.76 & 37.16 & 44.90 & 24.70 & \textbf{53.83} & 33.32 \\ \addlinespace[0.7pt]
 & $AP_{BEV}$ & 69.97 & 49.64 & 57.50 & 54.58 & 49.91 & 20.96 & 11.09 & 15.22 & 17.23 & 30.93 & 20.16 & 22.89 & 37.64 & 32.37 \\
\multirow{-2}{*}{MOS}
 & $AP_{3D}$ & 66.24 & 43.09 & 46.31 & 28.34 & 33.78 & 7.11 & 1.52 & 2.46 & 9.27 & 24.04 & 7.29 & 10.45 & 27.40 & 19.25 \\ \addlinespace[0.7pt]
 & $AP_{BEV}$ & 88.11 & 65.25 & 70.71 & 68.22 & 74.90 & 51.42 & 17.49 & 38.03 & 77.77 & 46.45 & 52.73 & 51.91 & 63.62 & \textbf{53.55} \\
\multirow{-2}{*}{LiRA-Merge}
 & $AP_{3D}$ & 76.42 & 56.12 & 56.05 & 47.09 & 63.21 & 34.77 & 14.34 & 22.82 & 65.45 & 41.45 & 44.52 & 40.86 & 53.33 & \textbf{40.52} \\ \bottomrule
\end{tabular}}
\caption{BEVFusion on K-RADAR under compound adverse-weather shifts and missing modalities ($-L$: missing LiDAR, $-R$: missing RADAR). Offline model-merging controls produce one fixed checkpoint before test evaluation, whereas TTA methods update on the naturally ordered unlabeled target stream. Shaded columns report averages, bold marks the best average within each block.}
\label{tab:merge_comp_sensor_deg_bev}
\end{center}
\end{table*}

\vspace{2pt}
\noindent\textbf{Baselines and Comparison Protocols.}
We report two baseline groups that answer complementary questions but do not follow the same deployment protocol. The first group consists of \emph{offline model-merging controls}, which construct one fixed checkpoint before test evaluation from the source-derived expert pool. Weight Averaging uses only the source checkpoints, whereas Task Arithmetic, TIES, and DARE-TIES select their merging scale on a labeled non-test target validation split, and AdaMerging learns its coefficients on an unlabeled non-test target calibration split. These methods test whether a fixed pre-test composition of source-derived checkpoints, potentially selected using held-out target data, is sufficient for the target condition.

The second group consists of \emph{online test-time adaptation baselines}, which receive the naturally ordered unlabeled test stream without a separate target-domain calibration phase. Each prediction is emitted before its corresponding update, and the adapted state is carried forward through the stream. LiRA-Merge, MOS, and CodeMerge are included in this group because they perform target-stream adaptation, even though they use checkpoint combination internally.

Because the two groups differ in their access to target data and in whether adaptation occurs during testing, their scores are not directly protocol matched. Results are therefore interpreted primarily within each block. Offline merging serves as a reference for the robustness attainable with a fixed checkpoint, while online TTA provides the direct protocol-matched comparison for LiRA-Merge.

\textit{Offline Model-Merging Controls:}
(1) \textbf{Weight Averaging (WA)}~\citep{wortsman2022model,choshen2022fusing} computes the parameter-wise mean of the expert checkpoints.
(2) \textbf{Task Arithmetic (TA)}~\citep{ilharco2023editing} adds scaled task vectors to the reference checkpoint.
(3) \textbf{TIES}~\citep{yadav2023ties} trims small updates and resolves sign conflicts before merging.
(4) \textbf{AdaMerging}~\citep{yang2023adamerging} learns layer-wise merging coefficients using an entropy-based objective on a held-out unlabeled target split.
(5) \textbf{DARE-TIES}~\citep{yu2024language} combines parameter dropping and rescaling with TIES merging.

\textit{Online Test-Time Adaptation Baselines:}
(1) \textbf{Tent}~\citep{wang2020tent} performs entropy-minimization-based adaptation.
(2) \textbf{CoTTA}~\citep{wang2022continual} mitigates forgetting and error accumulation during continual adaptation.
(3) \textbf{MemCLR}~\citep{vs2023towards} uses memory and contrastive learning for online domain adaptation.
(4) \textbf{DPO}~\citep{chen2024dpo} enforces prediction consistency through dual perturbations.
(5) \textbf{Reg-TTA3D}~\citep{reg_tta3d} adapts the bounding-box regression branch.
(6) \textbf{CodeMerge}~\citep{yang2025codemerge} retrieves and combines target-adapted checkpoints using compact detector-feature fingerprints.
(7) \textbf{MOS}~\citep{chen2025mos} maintains a trajectory bank and assembles historical checkpoints based on prediction similarity and feature complementarity.

\vspace{2pt}
\noindent\textbf{Implementation Details.}
For data pre-processing, voxel size, and point cloud range, we follow the official K-RADAR implementation~\citep{kradar}, except for L4DR, which adopts a voxel size of $[0.15,0.16,8]$. Source-domain models are trained with an initial learning rate of $10^{-3}$ until convergence. For the spectrum pool, we fine-tune each source expert for two epochs at $3\times10^{-4}$ while keeping the modality-specific encoders frozen.

At deployment, all online TTA methods follow the same label-free online protocol. Target batches arrive in natural order, each prediction is emitted before its update, and updated parameters are carried forward without replay. LiRA-Merge evaluates its frozen source-trained router on a four-frame sensor window. Offline model-merging controls instead produce one checkpoint before test evaluation and never update on the test stream.

\subsection{Weather and Modality Robustness}

\begin{table*}[t]
\centering
\renewcommand{\arraystretch}{1.1}
\begin{tabular*}{\textwidth}{@{\extracolsep{\fill}}lcccccccc@{}}
\toprule
Metric & Tent & MemCLR & CoTTA & DPO & Reg-TTA3D & CodeMerge & MOS & LiRA-Merge \\ \midrule
Time (s) $\downarrow$ & 1546.48 & 965.88 & 739.97 & 920.35 & 3759.36 & 1044.43 & 1038.12 & \textbf{372.00} \\ \bottomrule
\end{tabular*}
\caption{End-to-end wall-clock time for the same complete full-sensor K-RADAR Fog stream. All methods use the same evaluation pipeline and hardware; lower is better.}
\label{tab:adaptation_time}
\end{table*}

\vspace{2pt}
\noindent\textbf{Adverse-Weather Shifts.}
We first evaluate full-sensor clear-to-adverse weather adaptation on K-RADAR in \cref{tab:merge_comp_adv}. Within the protocol-matched online TTA block, LiRA-Merge achieves mean $AP_{BEV}/AP_{3D}$ scores of $70.19/55.92$. This improves the strongest competing online result for each metric by 6.51 points in $AP_{BEV}$ over CodeMerge and 5.61 points in $AP_{3D}$ over Tent. The gains are particularly pronounced under Fog, Rain, Light Snow, and Heavy Snow, indicating that updating only combinations of source-derived modality-reliance directions remains effective when the relative reliability of LiDAR and RADAR changes substantially.

\vspace{2pt}
\noindent\textbf{Compound Weather and Modality Loss.}
\Cref{tab:merge_comp_sensor_deg_bev} combines adverse weather with complete LiDAR or RADAR loss. The clear-trained BEVFusion detector retains reasonable performance when RADAR is absent but nearly collapses when LiDAR is missing, obtaining only $1.67/0.35$ mean $AP_{BEV}/AP_{3D}$. Offline merging recovers a substantial portion of this degradation, but neither static strategy consistently dominates across the two missing-modality states. This indicates that choosing one modality-specialized expert or constructing one fixed merged checkpoint is insufficient to handle the full range of compound shifts.

LiRA-Merge reaches $63.62/53.33$ under missing RADAR and $53.55/40.52$ under missing LiDAR. Within the protocol-matched online block, it improves over CodeMerge by 2.33 points in $AP_{BEV}$ and 7.20 points in $AP_{3D}$ under missing LiDAR, while remaining comparable under missing RADAR. These results show that the method does more than select a suitable source expert: it uses the condition-specific state only as an initialization and subsequently rebalances all source-derived task-vector directions using the unlabeled target stream.

\vspace{2pt}
\noindent\textbf{Cross-Dataset Missing-Modality Robustness.}
Detailed VoD missing-modality results are provided in \appx{E.1}. LiRA-Merge achieves the strongest result across every class, difficulty level, and missing-modality condition. Under missing LiDAR, for example, it obtains Car-Easy and Pedestrian-Easy scores of $31.74$ and $40.08$, compared with the best offline-merging values of $16.70$ and $20.00$. The improvements across K-RADAR and VoD indicate that online rebalancing over source-derived task vectors generalizes beyond the primary adverse-weather evaluation.

\subsection{Mechanism and Efficiency Analysis}

\begin{table}[t]
\centering
{\small
\renewcommand{\arraystretch}{1.05}
\setlength{\tabcolsep}{2.1pt}
\begin{tabular}{@{}lccrr@{}}
\toprule
Method & Init. & Online Update & $AP_{BEV}$ & $AP_{3D}$ \\
\midrule
\multicolumn{5}{c}{\textit{Static Reference}} \\
\midrule
Source detector & Src. & -- & 32.84 & 27.05 \\
Task Arithmetic & Fixed & -- & 57.79 & 42.09 \\
Matched Expert & Matched & -- & 55.15 & 43.14 \\
\midrule
\multicolumn{5}{c}{\textit{Online Adaptation}} \\
\midrule
Tent & Src. & BN params. & 47.86 & 38.48 \\
LiRA w/o router & Full & Merge coeffs. & 57.68 & 41.69 \\
LiRA + encoders & Route & Merge coeffs. + Enc. & 57.96 & 46.74 \\
\rowcolor{blue!5}
LiRA-Merge & Route & Merge coeffs. & \textbf{58.59} & \textbf{46.93} \\
\bottomrule
\end{tabular}}
\caption{Initialization and online-update ablation on K-RADAR, averaged over adverse-weather domains under missing-LiDAR and missing-RADAR conditions.}
\label{tab:mrr_scope_ablation}\label{tab:ablation}
\end{table}

\vspace{2pt}
\noindent\textbf{Adaptation Efficiency.}
\Cref{tab:adaptation_time} reports end-to-end wall-clock time for the same complete full-sensor Fog stream. LiRA-Merge precomputes and freezes the source-derived task vectors and optimizes only their merging weights at deployment. It therefore avoids both broad detector-level updates and online checkpoint retrieval or trajectory-bank assembly. LiRA-Merge completes the stream in 372.00 seconds, compared with 739.97 seconds for the fastest competing online method, corresponding to a $1.99\times$ speedup.

\vspace{2pt}
\noindent\textbf{Beyond Expert Selection and Static Merging.}
In \cref{tab:ablation}, Src. denotes source-checkpoint initialization, Fixed denotes a fixed offline merge, Full uses the full-state BN buffer and its associated coefficient initialization, and Route uses router-selected initialization. Matched denotes condition-aware expert selection using the known missing-modality state. The Online Update column specifies the parameter subset optimized on the target stream. Merge coeffs. updates only the task-vector coefficients, whereas Merge coeffs. + Enc. additionally updates the modality encoders; all remaining detector parameters are frozen.

Fixed Task Arithmetic reaches $57.79/42.09$ mean $AP_{BEV}/AP_{3D}$. As a diagnostic control, the Matched Expert selects the LiDAR-only expert under missing RADAR ($-R$) and the RADAR-only expert under missing LiDAR ($-L$), obtaining $55.15/43.14$. Its performance remains close to Task Arithmetic, indicating that selecting the apparently appropriate expert alone does not explain the gains of LiRA-Merge.

Online merge-coefficient adaptation without the router also remains near these static controls at $57.68/41.69$. Combining route-specific initialization with online coefficient adaptation instead reaches $58.59/46.93$, improving $AP_{3D}$ by 3.79 points over the Matched Expert, 4.84 points over Task Arithmetic, and 5.24 points over LiRA without the router. Thus, the router provides an adaptation-aware initial state rather than selecting a final expert model, after which all source-derived task vectors remain available for target-stream rebalancing. Additionally updating the modality encoders yields $57.96/46.74$, indicating that expanding the adaptation scope neither explains nor improves upon the gain from merge-coefficient adaptation.

Additional ablations, results on other benchmarks, and qualitative results are detailed in \appxs{E and F}.
\section{Conclusion}
\label{sec:conclusion}
We introduced LiRA-Merge, an online model-merging framework for test-time modality rebalancing in LiDAR--RADAR 3D detection. It derives aligned task vectors from Full, LiDAR-only, and RADAR-only source experts and adapts only their merging weights in the cross-modal interaction and detection-head modules. A source-trained router selects a condition-specific BN buffer and coefficient initialization, while all task vectors remain available for subsequent online rebalancing. Experiments across K-RADAR, View of Delft, and nuScenes show that LiRA-Merge improves robustness under adverse weather and complete modality loss. The ablation results further show that its gains are not explained by condition-matched expert selection or fixed merging alone. Its restricted update space also enables approximately twice the adaptation speed of the fastest competing online method.

\section*{Acknowledgments}
This work was supported by the National Research Foundation of Korea (NRF) grant funded by the Korea government (MSIT) (RS-2026-25473963) and by the Institute of Information \& Communications Technology Planning \& Evaluation (IITP) grant funded by the Korea government (MSIT) (IITP-2027-RS-2026-25617720, AI Star Fellowship Support Program).

\flushbottom
\bibliography{main}

\ifextended
\clearpage
\setcounter{secnumdepth}{3}
\appendix
\setcounter{page}{1}

\setcounter{section}{0}
\renewcommand{\thesection}{\Alph{section}}

\twocolumn[
\begin{center}
{\LARGE\bfseries Supplementary Material}\par
\vspace{4pt}
{\large\bfseries LiRA-Merge: Online Model Merging for Test-Time Modality Rebalancing in LiDAR--RADAR 3D Detection}
\end{center}
\vspace{8pt}
]

\section{Experimental Setup}
\label{sec:supp_datasets}

To evaluate the robustness of LiRA-Merge, we utilize three multi-modal 3D object detection benchmarks: K-RADAR~\citep{kradar}, View of Delft (VoD)~\citep{apalffy2022}, and nuScenes~\citep{caesar2020nuscenes}.

\vspace{2pt}
\noindent\textbf{K-RADAR.}
This dataset consists of 35,000 frames of synchronized 4D RADAR and LiDAR data, officially split into 17,458 samples for training and 17,536 for testing. It encompasses diverse weather conditions such as fog, rain, and heavy snow. Following the official protocol, we report $AP_{3D}$ and $AP_{BEV}$ for the Sedan class at an IoU threshold of 0.3.

\vspace{2pt}
\noindent\textbf{View of Delft (VoD).}
VoD contains 8,642 multi-modal frames captured in dense urban environments, divided into 5,331 training, 1,296 validation, and 2,015 testing samples. It focuses on vulnerable road users using 3+1D RADAR and LiDAR. Performance is evaluated using $AP_{3D}$ at the Easy, Moderate, and Hard difficulty levels across three categories with specific IoU thresholds: Car (0.5), Pedestrian (0.25), and Cyclist (0.25).

\vspace{2pt}
\noindent\textbf{nuScenes.}
A large-scale dataset featuring 1,000 driving scenes (700 for training, 150 for validation, and 150 for testing), containing approximately 40,000 annotated keyframes. Detection performance is reported using mean Average Precision (mAP) and the nuScenes Detection Score (NDS). The NDS is a comprehensive composite metric that accounts for translation, scale, orientation, and attribute errors across ten object classes.

\section{Implementation Details}
\label{supp:imple}

We adopt BEVFusion~\citep{liu2022bevfusion} and L4DR~\citep{l4dr} as our baseline architectures. All pretrained checkpoints are trained by strictly following the optimization schedules and hyperparameter settings described in their respective original papers. Because the standard BEVFusion framework is primarily designed for LiDAR--camera fusion, we modify its architecture to incorporate a dedicated RADAR branch alongside the LiDAR branch, enabling dual-modality LiDAR--RADAR processing. For the test-time adaptation baselines, we implement each method according to its official documentation. All models are initially trained on clear-weather source domains.

LiDAR and 4D RADAR preprocessing, voxel size, and point cloud range follow the official K-RADAR configuration~\citep{kradar}. We use a 64-beam LiDAR and 4D RADAR preprocessed with top-10\% power filtering. The default voxel size is set to (0.4m, 0.4m, 0.4m), with a point cloud range of $[0,72]$m along $X$, $[-6.4, 6.4]$m along $Y$, and $[-2, 6]$m along $Z$. For experiments involving L4DR, we use a voxel size of $[0.15, 0.16, 8]$m, following the original L4DR setup.

\vspace{2pt}
\noindent\textbf{Stage 1: Reliance Spectrum Pooling.}
The reference checkpoint is trained with multiple modality-retention ratios at an initial learning rate of $10^{-3}$. Starting from this common reference, we fine-tune the Full, LiDAR-only, and RADAR-only experts for two epochs at $3\times10^{-4}$ while freezing both modality encoders. The fixed pool therefore contains the reference and three aligned experts. The Full, Missing-LiDAR ($-L$), and Missing-RADAR ($-R$) routes maintain separate BN running statistics, which are excluded from parameter interpolation. MRR selects the route corresponding to the current modality state.

MRR is a lightweight three-way router that predicts Full, $-L$, or $-R$ from raw LiDAR and RADAR statistics. Each frame is summarized by normalized azimuth--range occupancy, range quantiles, and normalized quantiles of LiDAR intensity and RADAR power. Separate modality branches encode the current frame and temporal changes over a causal four-frame window, which is padded with the first frame until four frames arrive, and a three-way classification head selects the route. The selected router has 3,891 parameters.

MRR is trained only on K-RADAR Clear source sequences using sequence-disjoint splits and balanced Full, $-L$, and $-R$ examples. To distinguish sparse but present inputs from complete sensor loss, Full examples are augmented by jointly reducing the sampling density of both modalities, removing a common azimuth sector, applying range-dependent point dropout and coordinate jitter, and perturbing LiDAR intensity and RADAR power with random gain and additive noise. Both modalities remain nonempty. We train clean and perturbed views using cross-entropy and a prediction-consistency term with AdamW, a learning rate of $10^{-3}$, weight decay of $10^{-3}$, and batch size 128.

\begin{table*}[t!]
\begin{center}
\renewcommand{\arraystretch}{1.0}
\resizebox{0.99\textwidth}{!}{
\setlength{\tabcolsep}{4pt}
\begin{tabular}{l c c c c c c c c}
\toprule
\multirow{2}{*}{Method} & \multirow{2}{*}{Sensors} & \multicolumn{7}{c}{Clear $\rightarrow$ Adverse} \\ \cmidrule(lr){3-9}
 & & Overcast & Fog & Rain & Sleet & Lightsnow & Heavysnow & Avg. \\ \midrule
RTNH & R & 71.0/60.2 & 67.8/43.2 & 48.3/32.8 & 46.5/27.3 & 47.7/41.1 & 48.6/36.1 & 55.0/40.1 \\
PointPillars & L & 80.7/77.0 & 31.7/29.6 & 67.1/54.9 & 9.1/9.1 & 34.9/31.6 & 17.0/15.0 & 40.1/36.2 \\
VoxelNext & L & 88.2/73.0 & 69.8/49.4 & 78.1/62.5 & 22.6/20.0 & 70.7/63.3 & 55.4/45.5 & 63.3/52.3 \\
InterFusion & R+L & 89.0/79.0 & 68.0/46.8 & 70.4/58.3 & 14.3/14.1 & 62.3/60.0 & 50.5/42.5 & 59.1/50.1 \\
\rowcolor{blue!5}
BEVFusion & R+L & 88.3/76.4 & 64.2/54.9 & 74.0/62.1 & 23.5/18.8 & 71.9/59.4 & 55.6/42.8 & 62.9/52.4 \\
\rowcolor{red!5}
L4DR & R+L & 90.1/89.7 & 71.5/50.8 & 79.9/77.6 & 16.4/16.2 & 60.1/59.1 & 36.1/34.3 & 59.0/54.6 \\
Robo3D & R+L & 82.4/72.6 & 66.5/52.9 & 73.9/62.3 & 20.0/14.6 & 70.6/60.1 & 50.6/45.5 & 61.5/51.3 \\ \midrule
\rowcolor{blue!5}
BEVFusion + LiRA-Merge & R+L & 83.76/71.79 & 82.21/59.26 & 78.54/60.39 & 34.45/24.33 & 79.37/69.66 & 62.81/50.08 & 70.19/55.92 \\
\rowcolor{red!5}
L4DR + LiRA-Merge & R+L & 90.2/80.9 & 81.5/60.4 & 80.4/79.0 & 28.7/25.8 & 71.9/71.4 & 52.4/45.2 & 67.5/60.4 \\ \bottomrule
\end{tabular}}
\caption{Detection results with $AP_{BEV}/AP_{3D}$ for LiDAR-only, RADAR-only, multi-modal, and cross-domain 3D detectors on K-RADAR under weather variations (L: LiDAR, R: RADAR). Blue shading marks BEVFusion-based rows, while red shading marks L4DR-based rows.}
\label{tab:det_comp_adv}
\end{center}
\end{table*}

\begin{table*}[t!]
\begin{center}
\renewcommand{\arraystretch}{1.0}
\resizebox{\textwidth}{!}{
\setlength{\tabcolsep}{3pt}
\begin{tabular}{l | c | cc | cccccccccccc | cc}
\toprule
\multirow{3}{*}{Method} & \multirow{3}{*}{Metric} & \multicolumn{2}{c|}{Clear $\rightarrow$ Clear} & \multicolumn{12}{c|}{Clear $\rightarrow$ Adverse} & \multicolumn{2}{c}{Overall} \\ \cmidrule(lr){3-4} \cmidrule(lr){5-16} \cmidrule(lr){17-18}
 & & \multicolumn{2}{c|}{Clear} & \multicolumn{2}{c}{Overcast} & \multicolumn{2}{c}{Fog} & \multicolumn{2}{c}{Rain} & \multicolumn{2}{c}{Sleet} & \multicolumn{2}{c}{Lightsnow} & \multicolumn{2}{c|}{Heavysnow} & \multicolumn{2}{c}{Avg.} \\ \cmidrule(lr){3-4} \cmidrule(lr){5-6} \cmidrule(lr){7-8} \cmidrule(lr){9-10} \cmidrule(lr){11-12} \cmidrule(lr){13-14} \cmidrule(lr){15-16} \cmidrule(lr){17-18}
 & & ($-R$) & ($-L$) & ($-R$) & ($-L$) & ($-R$) & ($-L$) & ($-R$) & ($-L$) & ($-R$) & ($-L$) & ($-R$) & ($-L$) & ($-R$) & ($-L$) & ($-R$) & ($-L$) \\ \midrule

 & $AP_{BEV}$ & 60.4 & 9.1 & 72.5 & 0.0 & 40.2 & 0.0 & 53.3 & 0.0 & 15.0 & 0.0 & 44.6 & 0.0 & 35.8 & 0.0 & 46.0 & 1.3 \\
\multirow{-2}{*}{InterFusion}
 & $AP_{3D}$ & 57.5 & 9.1 & 61.6 & 0.0 & 22.2 & 0.0 & 50.6 & 0.0 & 14.7 & 0.0 & 33.3 & 0.0 & 35.4 & 0.0 & 39.3 & 1.3 \\ \midrule

\rowcolor{blue!5}
 & $AP_{BEV}$ & 82.3 & 4.3 & 88.6 & 0.0 & 63.4 & 2.5 & 74.3 & 0.7 & 24.4 & 0.0 & 77.4 & 2.2 & 56.0 & 4.6 & 66.6 & 2.0 \\
\rowcolor{blue!5}
\multirow{-2}{*}{BEVFusion}
 & $AP_{3D}$ & 71.3 & 2.9 & 76.0 & 0.0 & 55.7 & 0.6 & 62.2 & 0.0 & 19.5 & 0.0 & 66.1 & 1.5 & 43.0 & 0.0 & 56.3 & 0.7 \\ \midrule

\rowcolor{red!5}
 & $AP_{BEV}$ & 87.9 & 0.0 & 90.1 & 0.0 & 71.1 & 0.0 & 79.7 & 0.0 & 16.1 & 0.0 & 59.6 & 0.0 & 35.5 & 0.0 & 62.9 & 0.0 \\
\rowcolor{red!5}
\multirow{-2}{*}{L4DR}
 & $AP_{3D}$ & 87.2 & 0.0 & 81.3 & 0.0 & 49.3 & 0.0 & 69.8 & 0.0 & 15.9 & 0.0 & 51.8 & 0.0 & 33.8 & 0.0 & 55.6 & 0.0 \\ \midrule

 & $AP_{BEV}$ & 80.8 & 20.3 & 86.7 & 34.7 & 53.2 & 15.2 & 73.6 & 15.4 & 15.8 & 5.5 & 75.6 & 12.0 & 52.5 & 5.7 & 62.6 & 15.5 \\
\multirow{-2}{*}{Robo3D}
 & $AP_{3D}$ & 70.4 & 12.7 & 74.9 & 31.1 & 51.6 & 3.3 & 61.9 & 8.2 & 13.5 & 0.4 & 62.2 & 4.9 & 43.7 & 1.7 & 54.0 & 8.9 \\ \midrule \midrule

\rowcolor{blue!5}
 & $AP_{BEV}$ & 81.19 & 60.43 & 88.11 & 65.25 & 70.71 & 68.22 & 74.90 & 51.42 & 17.49 & 38.03 & 77.77 & 46.45 & 52.73 & 51.91 & 66.13 & 54.53 \\
\rowcolor{blue!5}
\multirow{-2}{*}{BEVFusion + LiRA-Merge} & $AP_{3D}$ & 70.16 & 51.03 & 76.42 & 56.12 & 56.05 & 47.09 & 63.21 & 34.77 & 14.34 & 22.82 & 65.45 & 41.45 & 44.52 & 40.86 & 55.74 & 42.02 \\ \midrule

\rowcolor{red!5}
 & $AP_{BEV}$ & 88.12 & 60.57 & 90.35 & 54.76 & 80.88 & 63.54 & 79.97 & 45.64 & 26.71 & 38.29 & 71.27 & 50.22 & 46.73 & 36.57 & 69.15 & 49.94 \\
\rowcolor{red!5}
\multirow{-2}{*}{L4DR + LiRA-Merge} & $AP_{3D}$ & 87.06 & 57.72 & 80.93 & 48.18 & 46.40 & 51.94 & 78.27 & 35.77 & 22.78 & 32.92 & 70.79 & 42.24 & 43.80 & 29.94 & 61.44 & 42.67 \\ \bottomrule
\end{tabular}}
\caption{Detailed $AP_{BEV}$ and $AP_{3D}$ results for LiDAR--RADAR detectors on K-RADAR with missing modalities in clear and adverse weather. $-L$ and $-R$ denote missing LiDAR and RADAR. Unmodified detectors use static evaluation, whereas LiRA-Merge rows use online TTA. Blue shading marks BEVFusion-based rows, while red shading marks L4DR-based rows.}
\label{tab:det_comp_adv_sensor_full}
\end{center}
\end{table*}

\vspace{2pt}
\noindent\textbf{Stage 2: Multi-modal Interaction Rebalancing.}
The MRR-selected route determines the BN statistics used for the current frame. After each prediction is emitted, Adam~\citep{Kingma2014AdamAM} with $(\beta_1,\beta_2)=(0.9,0.999)$ updates only the merging coefficients, using one coefficient per task vector shared across the merged layers, gradient clipping at 1.0, and at most 0.02 change per coefficient per frame. For the full-sensor streams in \cref{tab:merge_comp_adv}, the interaction and head layers are merged with a learning rate of $3\times10^{-4}$, coefficients bounded in $[0.1,0.7]$, and a penalty of weight $10^{-3}$ on the squared distance of the coefficients from their initialization. For the missing-modality streams in \cref{tab:merge_comp_sensor_deg_bev}, only the interaction layers are merged, with learning rates of $3\times10^{-3}$ under $-R$ and $3\times10^{-4}$ under $-L$, coefficients bounded in $[0,1]$, the same penalty with weight 0.1, and a penalty of weight 0.1 on the squared norm of the merged task-vector displacement normalized by the source parameter norm. These settings were selected on the evaluation streams, while the online updates themselves use no target labels. Repeated runs of the same configuration stay within 0.4 AP of the values reported in \cref{tab:merge_comp_adv,tab:ablation}. When the route changes, the corresponding BN statistics are applied before the next prediction.

For the softmax detection heads used by the K-RADAR BEVFusion and L4DR models, we rank prediction locations by their largest non-background class probability and retain up to 256 locations with a score of at least 0.05. If no location passes the threshold, we use the 256 highest-scoring locations to keep the online objective defined. The adaptation loss is the mean categorical entropy over all classes, including background, at the selected locations. For the sigmoid-based nuScenes head, we instead use the corresponding Bernoulli entropy.

\vspace{2pt}
\noindent\textbf{Compute.} Primary detector comparisons are conducted on a single NVIDIA RTX A6000 GPU per stream. On K-RADAR with the BEVFusion baseline, LiRA-Merge's online update consumes 4{,}660 MiB of GPU memory, lower than full fine-tuning because only the merging coefficients over cross-modal interaction layers and the detection head are trainable. \Cref{tab:efficiency_full} extends \cref{tab:adaptation_time} to missing-modality and Heavy Snow streams. LiRA-Merge is faster than every baseline in 27 of 28 comparisons, with CoTTA slightly faster on Fog without RADAR, and uses about 1.3 to 2.3 times the baseline peak memory because it keeps the pool parameters on the GPU.

\begin{table}[t]
\centering
\caption{End-to-end wall-clock time (s) for complete K-RADAR streams and peak GPU memory (MiB, per-process maximum including the CUDA context). All methods run sequentially on one RTX A6000, measured separately from \cref{tab:adaptation_time}. Tent is excluded from the $-L$ memory range because its run ended before sampling.}
\label{tab:efficiency_full}
\small
\setlength{\tabcolsep}{3pt}
\resizebox{\linewidth}{!}{\begin{tabular}{@{}lrrrr@{}}
\toprule
Method & Full Fog & $-R$ Fog & $-L$ Fog & Full H. Snow \\
\midrule
Tent       & 1,476 & 1,226 & 264   & 1,401 \\
CoTTA      & 705   & 354   & 611   & 759 \\
MemCLR     & 744   & 758   & 837   & 919 \\
DPO        & 940   & 922   & 895   & 998 \\
Reg-TTA3D  & 3,697 & 2,590 & 2,385 & 3,797 \\
CodeMerge  & 1,046 & 460   & 846   & 1,077 \\
MOS        & 931   & 784   & 870   & 940 \\
LiRA-Merge & 365   & 362   & 191   & 318 \\
\midrule
\multicolumn{5}{l}{\textit{Peak GPU memory (MiB)}} \\
Baselines  & 1,888--2,340 & 1,892--2,308 & 1,992--2,294 & 1,882--2,302 \\
LiRA-Merge & 3,990 & 2,964 & 2,962 & 4,382 \\
\bottomrule
\end{tabular}}
\end{table}

\section{Baseline Details}
\label{supp:baselines}
To compare how existing adaptation and model-merging approaches respond to changes in sensor reliability, we evaluate them under adverse weather and complete LiDAR or RADAR loss. The baselines include online TTA methods and offline model-merging methods, which differ in whether they adapt along the unlabeled target stream or deploy a fixed merged checkpoint. The following paragraphs summarize each method and the settings used in our experiments.

\subsection{3D Test-Time Adaptation Baselines}

\noindent\textbf{Tent}~\citep{wang2020tent}.
Tent updates model parameters during testing by minimizing the entropy of the model's predictions on the target data. This self-supervised objective encourages confident predictions without requiring target labels.

\vspace{2pt}
\noindent\textbf{CoTTA}~\citep{wang2022continual}.
Continual Test-Time Adaptation (CoTTA) is designed to mitigate catastrophic forgetting during continuous adaptation. It employs a weight-averaged teacher model and augmentation-averaged predictions to provide stable pseudo-labels, updating the student model via consistency loss.

\vspace{2pt}
\noindent\textbf{MemCLR}~\citep{vs2023towards}.
MemCLR aligns domain representations by utilizing a memory module and contrastive learning. It stores prototypical patterns of the target distribution in memory and uses them to generate positive and negative pairs, guiding the model to learn robust object-level features on the target domain.

\vspace{2pt}
\noindent\textbf{DPO}~\citep{chen2024dpo}.
Dual-Perturbation Optimization (DPO) enforces prediction consistency by applying adversarial perturbations to both the model weights and the input features. This optimization cultivates a flat loss landscape, enhancing the model's generalizability and robustness to noise in 3D object detection.

\vspace{2pt}
\noindent\textbf{Reg-TTA3D}~\citep{reg_tta3d}.
Reg-TTA3D specifically targets the bounding box regression branch for test-time adaptation. It utilizes a noise-consistency pseudo-label generation process and a confidence-guided regression refinement strategy to align the predicted box sizes with the target domain distribution accurately.

\vspace{2pt}
\noindent\textbf{MOS}~\citep{chen2025mos}.
MOS is an online TTA framework that maintains a trajectory bank of previously adapted checkpoints and assembles complementary historical knowledge for the current test batch.

\vspace{2pt}
\noindent\textbf{CodeMerge}~\citep{yang2025codemerge}.
CodeMerge is a generic trajectory-based TTA method that stores checkpoints generated during online target adaptation. Compact feature fingerprints and ridge leverage scores select informative historical checkpoints for whole-model merging. These checkpoints represent successive target-adaptation states rather than modality-specific reliance. LiRA-Merge instead constructs a fixed source-derived basis whose task vectors capture modality-specific adaptations. MRR identifies the current modality state, and online adaptation changes only the interaction and detection-head coefficients within this fixed basis. LiRA-Merge therefore rebalances sensor reliance without maintaining or retrieving target-trajectory checkpoints.

\vspace{2pt}
\noindent\textbf{Evaluation Protocol for TTA Baselines.}
All methods in this subsection follow the common label-free online TTA protocol defined in the main experimental setup. Updated parameters are carried across the naturally ordered target stream, and every target sample is evaluated exactly once. MOS and CodeMerge are categorized as TTA methods because they use information accumulated along the online target stream to update or assemble the deployed model.

For each baseline, we evaluate multiple candidate values for the learning rate, confidence threshold, and method-specific loss or regularization weights on held-out non-test validation data. We select the configuration with the strongest validation detection performance and fix it before evaluating the test stream.

Because the evaluated detectors use one-stage heads, components tied specifically to two-stage Faster R-CNN cannot be transferred directly. For MemCLR, we retain teacher-generated proposal locations, object features, logit distillation, memory updates, and the contrastive loss, while omitting the original RPN and RoI losses without introducing substitute losses. All methods otherwise follow the same online protocol.

\begin{table}[t!]
\begin{center}
\renewcommand{\arraystretch}{1.1}
\small
\setlength{\tabcolsep}{3pt}
\begin{tabular}{l ccc}
\toprule
\multirow{2}{*}{Methods} & \multicolumn{3}{c}{Clear $\rightarrow$ Clear} \\ \cmidrule(lr){2-4}
 & (-R) & (-L) & Avg. \\ \midrule
BEVFusion & 82.3/71.3 & 4.3/2.9 & 43.3/37.1 \\ \midrule
\multicolumn{4}{c}{\textit{Model Merging Baselines}} \\ \midrule
Weight Averaging & \textbf{79.7}/\textbf{69.5} & 55.5/45.3 & \textbf{67.6}/\textbf{57.4} \\
Task Arithmetic & 57.9/31.4 & \textbf{67.0}/34.8 & 62.5/33.1 \\
TIES & 51.4/40.4 & 66.9/\textbf{52.4} & 59.2/46.4 \\
AdaMerging & 74.5/\textbf{69.5} & 54.4/43.2 & 64.5/56.4 \\
DARE-TIES & 74.3/67.6 & 55.4/45.4 & 64.9/56.5 \\ \midrule
\multicolumn{4}{c}{\textit{Test-Time Adaptation (TTA) Baselines}} \\ \midrule
CodeMerge & 74.44/69.45 & 57.20/47.83 & 65.82/58.64 \\
MOS & 39.14/28.29 & 24.28/18.23 & 31.71/23.26 \\
LiRA-Merge & \textbf{81.19/70.16} & \textbf{60.43/51.03} & \textbf{70.81/60.60} \\ \bottomrule
\end{tabular}
\caption{BEVFusion on K-RADAR with missing modalities. Offline merging evaluates a fixed model, whereas TTA, including LiRA-Merge, updates on the unlabeled target stream. Bold marks the best within each block.}
\label{tab:merge_comp_sensor_clear}
\end{center}
\end{table}
\subsection{Model Merging Baselines}

\noindent\textbf{Weight Averaging}~\citep{wortsman2022model,choshen2022fusing}.
This baseline forms a single model by taking the parameter-wise mean of $n$ fine-tuned checkpoints,
$\theta_{\mathrm{merge}}=\frac{1}{n}\sum_{i=1}^{n}\theta_i$.
There are no learnable coefficients or validation-loss tuning steps.

\begin{table*}[t!]
\centering
\footnotesize
\setlength{\tabcolsep}{7.5pt}
\renewcommand{\arraystretch}{1.08}
\begin{tabular}{lcccc}
\toprule
Method & Car & Pedestrian & Cyclist & Average \\
\midrule
L4DR & 74.3/70.4/67.6 & 53.0/51.2/49.5 & 43.4/43.9/38.5 & 56.9/55.2/51.8 \\
\midrule
\multicolumn{5}{c}{\textit{Model Merging Baselines}} \\
\midrule
Task Arithmetic & 61.8/65.0/59.2 & 50.9/48.2/44.7 & 90.5/84.3/76.2 & 67.7/65.8/60.0 \\
TIES & 59.0/65.9/59.4 & 36.2/32.9/31.2 & 84.2/80.4/72.9 & 59.8/59.7/54.5 \\
DARE-TIES & 55.5/58.7/55.0 & 44.4/44.1/40.7 & 81.4/77.9/70.5 & 60.4/60.3/55.4 \\
AdaMerging & \textbf{63.3/66.4/59.5} & \textbf{54.4/51.8/48.6} & \textbf{93.5/86.7/78.2} & \textbf{70.4/68.3/62.1} \\
\midrule
\multicolumn{5}{c}{\textit{Test-Time Adaptation (TTA) Baselines}} \\
\midrule
Tent & 65.24/59.88/58.22 & 42.53/42.76/40.70 & 85.98/83.11/75.49 & 64.59/61.92/58.14 \\
CoTTA & 58.80/61.60/56.97 & 52.50/50.34/46.57 & 83.76/76.62/70.34 & 65.02/62.85/57.96 \\
MemCLR & 4.55/4.55/4.55 & 9.09/9.09/9.09 & 4.55/4.55/4.55 & 6.06/6.06/6.06 \\
DPO & 70.37/67.97/63.24 & 51.99/48.59/45.05 & 85.11/81.89/74.26 & 69.15/66.15/60.85 \\
Reg-TTA3D & 39.49/50.44/49.00 & 24.82/26.26/25.57 & 27.64/24.41/22.35 & 30.65/33.70/32.31 \\
CodeMerge & 70.17/67.62/60.37 & 45.82/43.48/39.78 & 84.03/79.23/72.30 & 66.67/63.44/57.49 \\
MOS & 37.92/43.88/43.35 & 25.31/26.18/25.79 & 45.31/39.28/37.85 & 36.18/36.44/35.67 \\
LiRA-Merge & \textbf{76.71/71.42/68.75} & \textbf{72.65/67.43/64.35} & \textbf{88.20/87.55/79.02} & \textbf{79.19/75.46/70.71} \\
\bottomrule
\end{tabular}
\caption{VoD full-sensor $AP_{3D}$ (Easy/Moderate/Hard). Offline merging evaluates a fixed model, whereas TTA, including LiRA-Merge, updates on the unlabeled target stream. Bold marks the best within each block.}
\label{tab:vod_both_sensors}
\end{table*}

\vspace{2pt}
\noindent\textbf{Task Arithmetic}~\citep{ilharco2023editing}.
Each fine-tuned model is represented by a task vector $\tau_i=\theta_i-\theta_0$, where $\theta_0$ is a reference checkpoint, typically a pretrained model. The merged model is
$\theta_{\mathrm{merge}}=\theta_0+\lambda\sum_{i=1}^{n}\tau_i$.
We select the global scale $\lambda$ by sweeping $\{0.1,0.2,\dots,1.0\}$ on a small validation split.

\vspace{2pt}
\noindent\textbf{TIES}~\citep{yadav2023ties}.
TIES proceeds in three steps. It trims small-magnitude updates, performs sign election to keep parameters with consistent update direction, then merges the surviving entries. As with Task Arithmetic, we sweep a global scale $\lambda$ over $0.1$ to $1.0$.

\vspace{2pt}
\noindent\textbf{AdaMerging}~\citep{yang2023adamerging}.
AdaMerging learns layer-wise coefficients on an unlabeled target calibration chunk by minimizing an entropy-based pseudo-loss over class-probability outputs. Coefficients are initialized to $\lambda_{\text{init}}=0.25$ and optimized via Adam at learning rate $1\times 10^{-4}$ and batch size $4$. The fitted coefficients are frozen before test-stream evaluation.

\vspace{2pt}
\noindent\textbf{DARE-TIES}~\citep{yu2024language}.
DARE-TIES applies element-wise Bernoulli masking before TIES to promote sparse, high-agreement updates. Each parameter is dropped with probability $p=0.9$, and the survivors are rescaled by $1/(1-p)$ to preserve the expectation. We again grid-search $\lambda\in\{0.1,\dots,1.0\}$ on a small validation split.

\begin{table*}[t!]
\centering
\renewcommand{\arraystretch}{1.0}
\footnotesize
    \setlength{\tabcolsep}{5pt}
    \begin{tabular}{l cc cc cc}
    \toprule
    \multirow{2}{*}{Method} & \multicolumn{2}{c}{\textbf{Full Modality (L+R)}} & \multicolumn{2}{c}{\textbf{Missing RADAR ($-R$)}} & \multicolumn{2}{c}{\textbf{Missing LiDAR ($-L$)}} \\
    \cmidrule(lr){2-3} \cmidrule(lr){4-5} \cmidrule(lr){6-7}
     & mAP & NDS & mAP & NDS & mAP & NDS \\ \midrule
    BEVFusion & 34.45 & 50.45 & 33.71 & 50.00 & 0.00 & 0.00 \\ \midrule
    \multicolumn{7}{c}{\textit{Model Merging Baselines}} \\ \midrule
    Weight Averaging & 1.00  & 10.52 & 0.92  & 7.37  & 0.00 & 0.00 \\
    Task Arithmetic & \textbf{32.28} & \textbf{48.71} & \textbf{31.65} & \textbf{48.39} & 0.00 & 0.00 \\
    TIES & 12.11 & 35.32 & 11.81 & 35.08 & 0.00 & 0.00 \\
    AdaMerging & 0.00 & 0.016 & 0.00 & 0.009 & 0.00 & 0.00 \\
    DARE-TIES   & 12.11 & 35.32 & 11.81 & 35.08 & 0.00 & 0.00 \\ \midrule
    \multicolumn{7}{c}{\textit{Test-Time Adaptation (TTA) Baselines}} \\ \midrule
    Tent          & 14.16 & 35.85 & 13.75 & 35.60 & 0.00 & 1.23 \\
    CoTTA    & 0.12 & 3.99 & 0.15 & 3.99 & 0.00 & 0.00 \\
    MemCLR    & 2.87 & 6.16 & 1.72 & 5.00 & 0.00 & 0.96 \\
    DPO            & 14.23 & 35.88 & 13.81 & 35.62 & 0.00 & 1.23 \\
    Reg-TTA3D        & 0.00 & 0.00 & 0.00 & 0.00 & 0.00 & 0.00 \\
    CodeMerge & 30.24 & 47.90 & 28.78 & 47.17 & 0.00 & 3.59 \\
    MOS            & 4.43 & 17.34 & 5.95 & 25.25 & 0.00 & 3.31 \\
    \textbf{LiRA-Merge} & \textbf{34.44} & \textbf{50.33} & \textbf{33.80} & \textbf{48.85} & \textbf{0.49} & \textbf{11.02} \\ \bottomrule
    \end{tabular}
\caption{Comprehensive nuScenes evaluation. Offline merging evaluates a fixed model, whereas TTA, including LiRA-Merge, updates on the unlabeled target stream. Bold marks the best within each block.}
\label{tab:nuscenes_comprehensive_final}
\end{table*}

\vspace{2pt}
\noindent\textbf{Evaluation Protocol for Merging Baselines.}
The model-merging baselines split into two groups by their data requirement:

\begin{table*}[t!]
\centering
\resizebox{\textwidth}{!}{
\renewcommand{\arraystretch}{1.0}
\setlength{\tabcolsep}{4pt}
\begin{tabular}{l |c c c c c c| c c c c c c| c c c c c c}
\toprule
\multirow{3}{*}{Method} & \multicolumn{6}{c}{Car (IoU = 0.5)} & \multicolumn{6}{c}{Pedestrian (IoU = 0.25)} & \multicolumn{6}{c}{Cyclist (IoU = 0.25)} \\ \cmidrule(lr){2-7} \cmidrule(lr){8-13} \cmidrule(lr){14-19}
 & \multicolumn{2}{c}{Easy} & \multicolumn{2}{c}{Mod.} & \multicolumn{2}{c}{Hard} & \multicolumn{2}{c}{Easy} & \multicolumn{2}{c}{Mod.} & \multicolumn{2}{c}{Hard} & \multicolumn{2}{c}{Easy} & \multicolumn{2}{c}{Mod.} & \multicolumn{2}{c}{Hard} \\ \cmidrule(lr){2-3} \cmidrule(lr){4-5} \cmidrule(lr){6-7} \cmidrule(lr){8-9} \cmidrule(lr){10-11} \cmidrule(lr){12-13} \cmidrule(lr){14-15} \cmidrule(lr){16-17} \cmidrule(lr){18-19}
 & (-R) & (-L) & (-R) & (-L) & (-R) & (-L) & (-R) & (-L) & (-R) & (-L) & (-R) & (-L) & (-R) & (-L) & (-R) & (-L) & (-R) & (-L) \\ \midrule
L4DR & 74.30 & 20.50 & 70.40 & 22.40 & 67.60 & 20.60 & 53.00 & 32.50 & 51.20 & 31.50 & 49.50 & 25.10 & 43.50 & 25.40 & 43.90 & 25.90 & 38.50 & 20.90 \\ \midrule
\multicolumn{19}{c}{\textit{Offline Model-Merging Controls}} \\ \midrule
Weight Averaging & 70.50 & \textbf{16.70} & 61.60 & \textbf{17.30} & 60.10 & \textbf{13.10} & 48.20 & 8.40 & 47.90 & 8.70 & 43.00 & 8.40 & 29.60 & \textbf{10.10} & 31.40 & \textbf{11.20} & 31.60 & \textbf{11.20} \\
Task Arithmetic & \textbf{73.10} & 0.00 & \textbf{70.10} & 2.30 & \textbf{62.20} & 2.30 & 49.60 & 0.40 & \textbf{50.90} & 0.50 & 45.00 & 0.50 & 26.30 & 0.30 & 26.20 & 0.60 & 25.90 & 0.60 \\
TIES & 72.90 & 0.00 & 69.60 & 2.30 & 61.90 & 2.30 & \textbf{52.30} & 0.50 & 50.50 & 0.50 & 48.80 & 0.50 & 33.00 & 0.60 & 33.20 & 0.70 & \textbf{26.00} & 0.80 \\
AdaMerging & 71.00 & 3.10 & 68.20 & 2.40 & 60.80 & 2.30 & 40.00 & \textbf{20.00} & 41.60 & \textbf{15.70} & 38.60 & \textbf{15.30} & 23.90 & 9.10 & 25.20 & 9.10 & 24.70 & 9.10 \\
DARE-TIES & 72.40 & 0.10 & 69.30 & 2.30 & 61.80 & 2.30 & 49.50 & 0.60 & 50.70 & 0.60 & \textbf{49.30} & 0.60 & \textbf{33.30} & 0.40 & \textbf{33.50} & 0.60 & \textbf{26.00} & 0.60 \\ \midrule
\multicolumn{19}{c}{\textit{Test-Time Adaptation (TTA) Baselines}} \\ \midrule
Tent & 28.10 & 1.10 & 40.70 & 9.10 & 35.60 & 9.10 & 15.00 & 4.50 & 16.90 & 4.50 & 16.70 & 4.50 & 18.30 & 3.00 & 18.90 & 3.00 & 17.20 & 3.00 \\
CoTTA & 52.70 & 0.00 & 54.30 & 9.10 & 49.20 & 9.10 & 30.70 & 2.70 & 31.60 & 3.90 & 29.60 & 4.00 & 20.00 & 1.80 & 19.00 & 1.80 & 18.20 & 1.80 \\
MemCLR & 0.10 & 0.00 & 0.10 & 0.00 & 0.10 & 0.00 & 1.50 & 6.50 & 9.10 & 9.10 & 9.10 & 9.10 & 0.00 & 0.60 & 0.00 & 0.60 & 0.00 & 0.60 \\
DPO & \textbf{68.90} & 3.00 & \textbf{65.70} & 4.50 & \textbf{59.20} & 4.50 & 43.20 & \textbf{9.20} & 39.70 & \textbf{9.20} & 37.70 & \textbf{9.20} & 25.10 & 4.10 & 25.10 & 4.10 & 24.00 & 3.70 \\
Reg-TTA3D & 0.40 & 0.40 & 4.40 & 0.80 & 4.70 & 0.60 & 4.60 & 3.00 & 9.40 & 3.40 & 9.70 & 3.30 & 0.50 & 2.30 & 0.60 & 2.30 & 0.70 & 2.30 \\
CodeMerge & 45.45 & 0.01 & 39.79 & 0.03 & 35.22 & 0.02 & 25.22 & 0.27 & 23.77 & 0.30 & 21.14 & 0.29 & 14.82 & 0.77 & 15.13 & 0.70 & 14.18 & 0.48 \\
MOS & 13.84 & 0.01 & 21.06 & 0.03 & 19.04 & 0.02 & 15.89 & 0.27 & 19.55 & 0.30 & 17.73 & 0.29 & 0.15 & 0.77 & 0.25 & 0.70 & 0.25 & 0.48 \\
LiRA-Merge & \textbf{80.79} & \textbf{31.74} & \textbf{74.32} & \textbf{33.78} & \textbf{68.74} & \textbf{29.62} & \textbf{61.28} & \textbf{40.08} & \textbf{57.89} & \textbf{35.43} & \textbf{54.64} & \textbf{32.13} & \textbf{83.66} & \textbf{68.46} & \textbf{78.19} & \textbf{62.78} & \textbf{72.33} & \textbf{55.66} \\ \bottomrule
\end{tabular}}
\caption{VoD 3D detection with missing modalities ($-L$: missing LiDAR, $-R$: missing RADAR). Bold marks the best result within each protocol block.}
\label{tab:vod_sensor_deg}
\end{table*}

\begin{itemize}[leftmargin=1.5em]
\item \emph{Label-required (Task Arithmetic, TIES, DARE-TIES).} These methods select a global scale $\lambda$ by sweeping $\{0.1, 0.2, \dots, 1.0\}$ on a small \emph{labeled} target validation split drawn from non-test data, since they have no unsupervised objective and require a label-driven selection signal to pick $\lambda$. Weight Averaging has no scale hyperparameter. Each resulting merged checkpoint is then deployed on the target test split.
\item \emph{Label-free (AdaMerging~\citep{yang2023adamerging}).} AdaMerging learns merging coefficients on an unlabeled non-test calibration chunk and freezes them before evaluation.
\end{itemize}
The two baseline groups retain their native deployment protocols. Model Merging Baselines use offline model merging followed by static merged-model evaluation, whereas Test-Time Adaptation (TTA) Baselines follow the common online TTA protocol: each prediction is emitted before its update and updated parameters are carried forward without replay. LiRA-Merge belongs to the TTA group because it updates its merging coefficients after each prediction. Online TTA rows are the protocol-matched comparisons for LiRA-Merge. Classical model-merging studies typically assume a large pretrained backbone and merge checkpoints fine-tuned on small downstream datasets, as in vision transformers~\citep{dosovitskiy2020image} and foundation models~\citep{touvron2023llama}. In multi-modal 3D detection, detectors are often trained from scratch, and naive interpolation between independently trained checkpoints can encounter a performance barrier~\citep{neyshabur2020being}. LiRA-Merge instead composes aligned modality-interaction patterns from one fixed source-constructed basis.

\section{Additional Related Work}

\noindent\textbf{Cross-Modal Architectures and Fusion Strategies.}
3D object detection has evolved from single-modality encoders~\citep{pointpillar, zhou2018voxelnet, shi2020pv, voxelnext, wu2024point} to multi-modal fusion frameworks. Early methods projected sparse RADAR or LiDAR into image planes or low-resolution grids for concatenation- or attention-based fusion~\citep{yang2020radarnet, wang2020high, nobis2021radar, wang2022multi, Wang_2023_CVPR, Nabati2020CenterFusionCR, kim2020grif, sindagi2019mvx, li2022modality}. With elevation-aware 4D RADAR~\citep{kradar, kong2023rtnh+, tan20223, liu2023smurf}, later detectors perform 3D fusion in unified BEV or voxel spaces~\citep{liu2022bevfusion, liang2022bevfusion, wang2023unitr, wang2024unibev, chen2023futr3d, kim2023crn, craft, cramnet, VirConv, Bai2022TransFusionRL, wang2021pointaugmenting, yin2021multimodal, chen2022deformable, song2024graphbev, ge2023metabev}, including neighborhood- and prompt-based LiDAR--RADAR alignment~\citep{chae2024towards, chae2024lidar}. Recent LiDAR--camera detectors improve sparse cross-modal interaction and BEV construction through virtual key instances and efficient view transformation~\citep{yu2025vikienet, lee2025evt}. Recent RADAR--camera detectors instead use query-based cross-view sampling or explicit RADAR-hit distributions~\citep{chu2025racformer, long2025riccardo}. Robust fusion architectures also prepare for sensor failures through modality-specific experts or a unified canonical representation for varying sensor subsets~\citep{park2025resilient, paek2025asf}. These methods improve the source-trained fusion architecture or prepare it for anticipated failures. LiRA-Merge addresses label-free deployment-time changes in modality reliability and availability without redesigning the detector, and is evaluated with both BEVFusion~\citep{liu2022bevfusion} and L4DR~\citep{l4dr}.

\begin{table*}[t!]
\centering
\scriptsize
\setlength{\tabcolsep}{3pt}
\begin{tabular*}{\textwidth}{@{\extracolsep{\fill}}llrrrrrr@{}}
\toprule
Evaluation & Frames & Route match & Full recall & $-L$ recall & $-R$ recall & Spurious switches & Max lag (frames) \\
\midrule
Per-weather modality-change streams & 65,742 & 65,742/65,742 & 32,898/32,898 & 16,422/16,422 & 16,422/16,422 & 0 & 0 \\
Continuous weather-and-modality-change streams & 65,742 & 65,742/65,742 & 32,898/32,898 & 16,422/16,422 & 16,422/16,422 & 0 & 0 \\
K-RADAR $\rightarrow$ VoD transfer & 240 & 240/240 & 120/120 & 60/60 & 60/60 & 0 & 0 \\
\bottomrule
\end{tabular*}
\caption{Targeted MRR routing diagnostic on controlled test streams with predefined changes in modality availability. $-L$ and $-R$ denote Missing LiDAR and Missing RADAR. Route-match and recall entries report agreement with the configured input state as match/support counts. Spurious switches are route changes outside the predefined state boundaries. Max lag counts frames from a predefined input-state change to the first matching route.}
\label{tab:mrr_indomain}
\end{table*}

\vspace{2pt}
\noindent\textbf{Model Merging and Mode Connectivity.}
Parameter-space merging offers an efficient alternative to ensembles and model selection~\citep{arpit2022ensemble, li2022ensemble, wortsman2022model}. Task-vector and conflict-aware methods typically combine task-specialized checkpoints into a single model~\citep{ilharco2023editing, yang2024model, yadav2023ties, yu2024language}, while mode-connectivity studies characterize when such combinations remain in a low-loss region~\citep{frankle2020linear, entezari2021role, neyshabur2020being}. Recent work also studies continual merging when task models arrive sequentially~\citep{tang2025onthefly}. MOS and CodeMerge construct or reuse checkpoints produced along a target adaptation trajectory for autonomous-driving TTA~\citep{chen2025mos, yang2025codemerge}. LiRA-Merge uses merging for a different purpose. Its source checkpoints span modality-reliance patterns before deployment, and the target stream rebalances these fixed source-derived patterns instead of building a collection of target-adapted checkpoints.

\vspace{2pt}
\noindent\textbf{Robust Perception in Adverse Weather and Sensor Degradation.}
Standard detectors are vulnerable to adverse weather, sensor corruption, and missing inputs~\citep{sheeny2021radiate, caesar2020nuscenes, zhang2023perception, survey, survey2019, survey2022, apalffy2022}. Prior work primarily builds robustness into source training or the detector architecture through weather-resilient representations, cross-modal distillation, uncertainty estimation, and dynamic fusion~\citep{guo2024fadet, piroli2023towards, zhang2024tl, su2024object, huang2024sunshine, qian2021robust, 9829218, Drews2022DeepFusionAR, kd, palladin2024samfusion, wu2025rlrfusion, chen2025hyperdimensional, cho2024cocoon}. LiRA-Merge instead treats changing sensor reliability as a deployment-time adaptation problem. It adjusts modality reliance as conditions evolve, including when one modality becomes completely unavailable, while retaining the underlying detector architecture.

\vspace{2pt}
\noindent\textbf{Domain Adaptation and Generalization.}
Unsupervised domain adaptation and domain generalization improve robustness through target-domain alignment or source-side preparation for anticipated shifts~\citep{zhang2024pseudo, li2024domain, hegde2024attentive, chen2024cmt, uda, Chang2024CMDACA, paek2025asf, ssda, saltori2020sf-uda3d}. Recent 3D detection work improves cross-domain LiDAR transfer by preserving local geometric structure~\citep{malic2025gblobs}. Test-time adaptation instead responds to an unlabeled target stream during deployment~\citep{mirza2023mate, hu2025adaptive, lin2024monotta}. Recent online TTA work emphasizes streaming protocols and optimization stability~\citep{wang2025lost}, while LearnableBN adapts normalization for robust object detection in self-driving~\citep{liao2026batchnorm}. Most of these methods treat the shift as a general detector-adaptation problem. LiRA-Merge focuses specifically on changes in the relative reliability and availability of LiDAR and RADAR, using source-derived modality specialists to structure online rebalancing.

\section{Additional Experiments}
\label{sec:supp_results}

\subsection{Additional Benchmark Analyses}
\noindent\textbf{Detector Architecture and Missing-Modality Comparison.}
We compare three groups: single-modal RTNH~\citep{kradar}, PointPillars~\citep{pointpillar}, and VoxelNext~\citep{voxelnext}, multi-modal InterFusion~\citep{interfusion}, BEVFusion~\citep{liu2022bevfusion}, and L4DR~\citep{l4dr}, and the domain-generalization baseline Robo3D~\citep{robo3d}. BEVFusion replaces its camera branch with a 4D-RADAR branch, and Robo3D is extended to receive both LiDAR and RADAR. Under the clear-to-adverse weather shift, \cref{tab:det_comp_adv} shows that detector reliability varies substantially by weather and modality. \Cref{tab:det_comp_adv_sensor_full} further reports per-weather missing-modality results. For both BEVFusion and L4DR, the degradation is markedly more pronounced when LiDAR is missing than when RADAR is missing, revealing strong reliance on LiDAR. LiRA-Merge recovers part of the missing-LiDAR degradation. The L4DR bridge uses the same source-trained MRR and online coefficient update as the BEVFusion bridge, and this transfer is assessed through end-to-end detection on unlabeled adverse-weather frames rather than through routing labels.

\vspace{2pt}
\noindent\textbf{Clear-Weather Missing-Modality Results on K-RADAR.}
\Cref{tab:merge_comp_sensor_clear} provides an additional analysis of BEVFusion on K-RADAR with a missing modality in the clear-weather source domain, isolated from environmental shifts. While baseline BEVFusion maintains high performance when RADAR is missing, it almost entirely collapses without LiDAR (4.3/2.9), reflecting an extreme dependency on LiDAR geometry. The offline block measures recovery from fixed checkpoint combination alone. Within the online TTA block, LiRA-Merge achieves the strongest average of $70.81/60.60$ by preserving performance in both missing-modality conditions.

\begin{figure*}[t!]
\centering
\includegraphics[width=\linewidth]{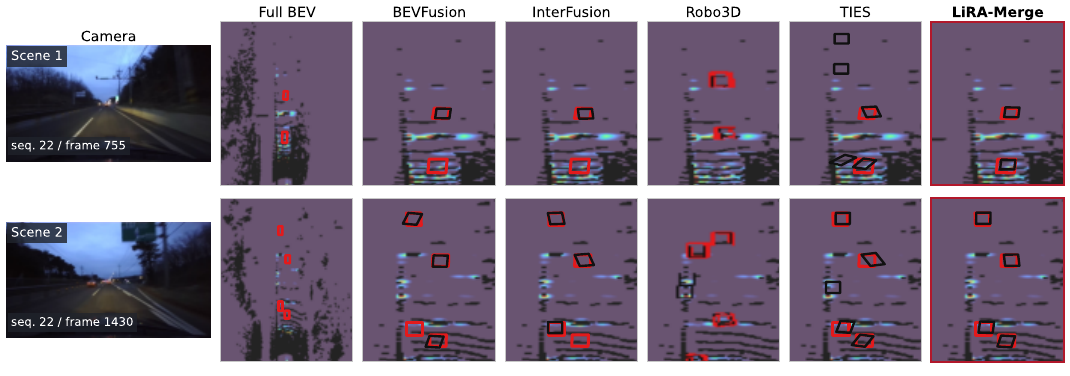}
\caption{Selected qualitative examples on K-RADAR under overcast weather. From left to right, each row shows the camera context, the full LiDAR--RADAR BEV, and a common enlarged BEV crop for BEVFusion~\citep{liu2022bevfusion}, InterFusion~\citep{interfusion}, Robo3D~\citep{robo3d}, BEVFusion{+}TIES~\citep{yadav2023ties}, and BEVFusion{+}LiRA-Merge. Red boxes denote ground truth and black boxes denote predictions at confidence $\geq 0.3$. All methods use the same frame, coordinates, and crop within each row.}
\label{fig:qual_supp_overcast}
\end{figure*}

\begin{figure*}[t!]
\centering
\vspace{5pt}
\includegraphics[width=\linewidth]{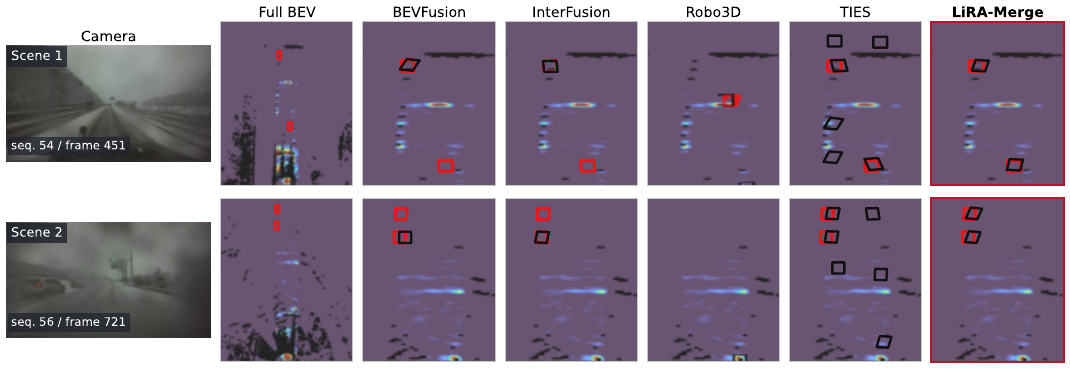}
\caption{Selected qualitative examples on K-RADAR under heavy-snow weather. The layout and method order follow \cref{fig:qual_supp_overcast}. Red boxes denote ground truth and black boxes denote predictions at confidence $\geq 0.3$. Every method uses the same frame, coordinates, and crop within each row.}
\label{fig:qual_supp_heavysnow}
\end{figure*}

\vspace{2pt}
\noindent\textbf{Full-Sensor Results on VoD.}
\Cref{tab:vod_both_sensors} summarizes full-sensor 3D detection on VoD. The offline block gives the fixed-combination reference, led by AdaMerging at 70.4/68.3/62.1 Easy/Moderate/Hard $AP_{3D}$. Within the protocol-matched online TTA block, LiRA-Merge obtains 79.19/75.46/70.71.

\vspace{2pt}
\label{sec:supp_vod_missing}
\noindent\textbf{Detailed VoD Missing-Modality Results.}
\Cref{tab:vod_sensor_deg} reports the complete class- and difficulty-level results for missing LiDAR and missing RADAR on View of Delft (VoD). Offline model-merging controls produce one fixed checkpoint before evaluation, whereas online TTA methods update on the naturally ordered unlabeled target stream.

\vspace{2pt}
\noindent\textbf{Full and Missing-Modality Results on nuScenes.}
\Cref{tab:nuscenes_comprehensive_final} evaluates the modified LiDAR--RADAR BEVFusion under Full, Missing RADAR, and Missing LiDAR conditions. The unadapted baseline is strongly LiDAR-dependent and falls to 0.00/0.00 mAP/NDS when LiDAR is missing. LiRA-Merge obtains 34.44/50.33, 33.80/48.85, and 0.49/11.02 mAP/NDS for Full, Missing RADAR, and Missing LiDAR, respectively. It exceeds CodeMerge in all three conditions, although performance under Missing LiDAR remains limited.

\subsection{Additional Mechanism and Component Analysis}

\begin{table}[t!]
\begin{center}
\renewcommand{\arraystretch}{1.1}
\small
\centering
\resizebox{0.46\textwidth}{!}{
\begin{tabular}{l ccc}
\toprule
\multirow{2}{*}{Methods} & \multicolumn{3}{c}{Clear $\rightarrow$ Adverse} \\ \cmidrule(lr){2-4}
 & ($-R$) & ($-L$) & Avg. \\ \midrule
Availability-Matched Expert (no TTA) & 57.59/46.38 & 52.70/39.90 & 55.15/43.14 \\ \midrule
\multicolumn{4}{c}{\textit{Test-Time Adaptation (TTA) Baselines}} \\ \midrule
Tent & 38.33/31.19 & 38.56/29.54 & 38.45/30.37 \\
CoTTA & 43.05/29.30 & 46.69/30.29 & 44.87/29.80 \\
MemCLR & 2.49/1.61 & 21.80/15.70 & 12.14/8.65 \\
DPO & 8.15/4.52 & 46.13/33.30 & 27.14/18.91 \\
Reg-TTA3D & 46.45/37.57 & 53.29/35.67 & 49.87/36.62 \\
CodeMerge & 58.51/48.04 & 52.07/39.85 & 55.29/43.95 \\
MOS & 35.40/14.35 & 43.55/32.12 & 39.47/23.24 \\
LiRA-Merge & \textbf{63.62/53.33} & \textbf{53.55/40.52} & \textbf{58.59/46.93} \\ \bottomrule
\end{tabular}}
\caption{K-RADAR missing-modality results across all six adverse-weather conditions with known modality availability. The modality-availability state of each target stream is provided, and each method starts from the source expert matched to the available sensor configuration. Values are averaged over Overcast, Fog, Rain, Sleet, Light Snow, and Heavy Snow and reported as $AP_{BEV}/AP_{3D}$.}
\label{tab:known_availability_tta}
\end{center}
\end{table}

\begin{figure*}[t!]
\centering
\vspace{5pt}
\includegraphics[width=\linewidth]{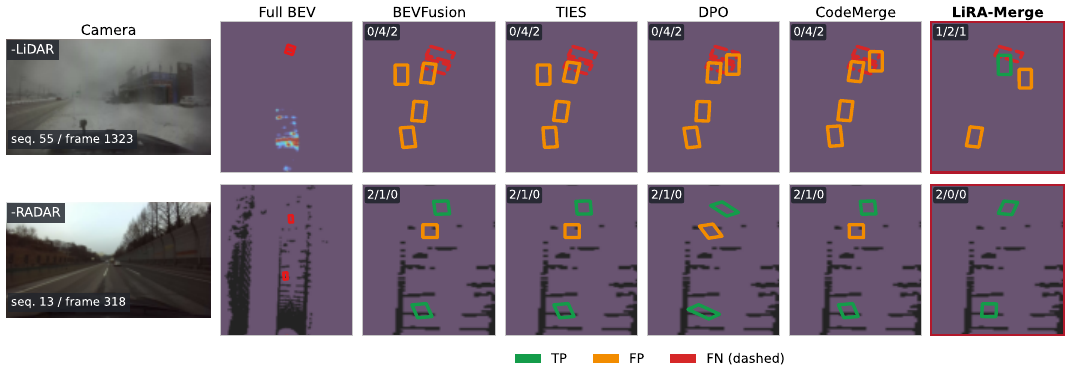}
\caption{Selected missing-modality examples on K-RADAR. The first row removes LiDAR ($0{:}1$) under heavy snow and the second removes RADAR ($1{:}0$) under overcast weather. From left to right, each row shows camera context, the full available-sensor BEV, and a common enlarged crop for BEVFusion~\citep{liu2022bevfusion}, BEVFusion{+}TIES~\citep{yadav2023ties}, DPO, CodeMerge, and BEVFusion{+}LiRA-Merge. Green, orange, and dashed red boxes denote TP, FP, and FN, respectively, under BEV IoU $\geq 0.3$. Inset numbers report TP/FP/FN. Predictions use confidence $\geq 0.3$, and all methods share the same frame, ground truth, coordinates, and crop within each row.}
\label{fig:qual_supp_missing}
\end{figure*}

\noindent\textbf{Adaptation with Known Modality Availability.}
\Cref{tab:known_availability_tta} reports a control in which the modality-availability state of each target stream is known and every method is initialized with the corresponding source expert. Unlike the standard setting, in which MRR infers this state from raw sensor input, this control provides the state directly. It therefore removes routing uncertainty and tests whether the performance gain can be explained by selecting a modality-compatible expert alone. The Availability-Matched Expert obtains $55.15/43.14$ average $AP_{BEV}/AP_{3D}$ without adaptation, while LiRA-Merge reaches $58.59/46.93$, improving the two metrics by 3.44 and 3.79 points. LiRA-Merge retains the full source-derived expert basis after matched initialization and rebalances it through online merging. The improvement over direct expert selection therefore demonstrates the additional benefit of merging the source-derived reliance directions on the target stream. LiRA-Merge also exceeds the strongest alternative TTA method, CodeMerge, at $55.29/43.95$.

\vspace{2pt}
\noindent\textbf{MRR Routing Diagnostic.}
\Cref{tab:mrr_indomain} evaluates whether MRR identifies exact sensor availability and responds when the available modalities change. We construct controlled test streams that change the input among Full, $-L$, and $-R$ at predefined frame boundaries. The two state orders are Full $\rightarrow$ $-R$ $\rightarrow$ $-L$ $\rightarrow$ Full and Full $\rightarrow$ $-L$ $\rightarrow$ $-R$ $\rightarrow$ Full. We evaluate these orders separately within each of the six adverse-weather splits and in a continuous stream that changes both weather and modality. We also evaluate all-Full controls. Match/support counts make the evaluation size explicit. Across the constructed streams, the predicted route agrees with the configured input state for all reported frames. The all-Full controls contain no $-L$ or $-R$ instances and are therefore excluded from the class-recall columns. No missing-modality route is observed in those controls over 65,742 frames.

At each predefined state boundary, the router produces the matching route on the first frame, yielding an observed maximum lag of zero frames. This result is specific to exact modality absence and does not imply the same behavior under partial attenuation, transient corruption, sensor noise, or temporal misalignment. The 240-frame VoD result provides limited evidence of cross-benchmark compatibility without target calibration, rather than comprehensive transfer validation. The MLP takes 0.176 ms on CPU. Including continuous-statistic extraction and queue maintenance, steady-state p95 routing latency in the VoD bridge is 2.81--7.69 ms, at most approximately 4.0\% of the measured online prediction-and-update time.

\vspace{2pt}
\noindent\textbf{Analysis of Lower-Performing Settings.}
With both sensors, LiRA-Merge trails Tent in Sleet and the source detector in Overcast (\cref{tab:merge_comp_adv}). \Cref{tab:bn_tradeoff} adds per-frame BN-statistics updates to LiRA-Merge. The update raises Sleet $AP_{BEV}/AP_{3D}$ from 34.45/24.33 to 46.71/28.28, close to Tent, but lowers Fog $AP_{3D}$ from 59.26 to 51.60. Fixed source BN statistics therefore help in Fog but limit adaptation in Sleet, where the weather shift strongly changes the feature statistics. In Sleet, LiRA-Merge also has lower recall within 20\,m than Tent (0.56 vs.\ 0.62 at confidence 0.3) and lower AP in every distance range despite higher precision, indicating weaker confidence ranking between correct and false detections. Overcast is the mildest shift from the clear source, and every merging-based method loses $AP_{3D}$ relative to the source detector there. LiRA-Merge loses the least among them, and updating BN statistics does not recover this gap, indicating a cost of departing from the source state when the shift is small.

\begin{table}[t]
\centering
\caption{Effect of per-frame BN-statistics updates on LiRA-Merge with both sensors ($AP_{BEV}/AP_{3D}$, K-RADAR, BEVFusion). LiRA-Merge uses the \cref{tab:merge_comp_adv} configuration.}
\label{tab:bn_tradeoff}
\small
\resizebox{\linewidth}{!}{
\begin{tabular}{@{}lccc@{}}
\toprule
Method & Overcast & Fog & Sleet \\
\midrule
LiRA-Merge & 83.76/71.79 & 82.21/59.26 & 34.45/24.33 \\
+ BN statistics & 82.95/71.02 & 83.73/51.60 & 46.71/28.28 \\
+ BN statistics and affine & -- & 71.67/43.25 & 46.04/26.91 \\
Tent & 84.47/76.45 & 71.62/45.19 & 46.58/30.71 \\
\bottomrule
\end{tabular}}
\end{table}

\section{Qualitative Comparison}
\label{sup:qual}

We present selected K-RADAR examples under overcast and heavy-snow weather and under complete LiDAR or RADAR loss. The camera column provides visual context, while the Full BEV column shows the spatial extent of the scene with ground-truth boxes in red. \Cref{fig:qual_supp_overcast,fig:qual_supp_heavysnow} use clean prediction overlays to emphasize spatial agreement across methods at a readable scale. Each method is shown over the same enlarged crop, with ground truth in red and predictions in black, allowing retained detections, missed objects, and additional predictions to be compared at identical coordinates. \Cref{fig:qual_supp_missing} instead uses an error-aware representation to expose the composition of detection errors under complete sensor loss. Green, orange, and dashed red boxes denote true positives, false positives, and false negatives, respectively, under BEV IoU $\geq 0.3$, and each inset reports the corresponding TP/FP/FN counts. All predictions use confidence $\geq 0.3$. The two representations serve complementary purposes: clean overlays emphasize spatial comparison, while error-aware overlays make sensor-loss failure patterns explicit. These selected examples provide qualitative diagnostics, whereas the preceding tables report aggregate performance.

\section{Limitations}
LiRA-Merge currently focuses on two 3D sensing modalities, LiDAR and RADAR. Extending the framework to more modalities increases the number of possible reliance configurations and can enlarge the source expert pool, motivating factorized or shared expert bases that scale without enumerating every sensor combination. Constructing the current pool also requires separate short source-side fine-tuning runs for the Full, LiDAR-only, and RADAR-only experts, which adds a one-time training and storage cost before deployment. Extending the framework to 2D modalities such as cameras further introduces different degradation patterns, including illumination changes and lens artifacts, beyond the geometric degradation observed in 3D point clouds. Future work will study scalable expert construction and unified rebalancing across larger 2D--3D sensor suites.

\clearpage
\clearpage

\fi

\end{document}